\documentclass{article} % For LaTeX2e
\let\paperaddcontentsline\addcontentsline
\usepackage{iclr2027_conference,times}
\let\addcontentsline\paperaddcontentsline

\usepackage{amsmath,amsfonts,bm}

\def\eqref#1{equation~\ref{#1}}
\def\1{\bm{1}}

\DeclareMathAlphabet{\mathsfit}{\encodingdefault}{\sfdefault}{m}{sl}
\SetMathAlphabet{\mathsfit}{bold}{\encodingdefault}{\sfdefault}{bx}{n}

\usepackage{hyperref}
\usepackage{url}

\usepackage{graphicx}
\usepackage{xcolor}
\usepackage{xspace}
\usepackage{amsmath}
\usepackage{cleveref}
\usepackage{framed}
\usepackage{mdframed}
\usepackage{multirow}
\usepackage{booktabs}
\usepackage{array}
\usepackage{longtable}
\usepackage{listings}
\usepackage{pifont}% http://ctan.org/pkg/pifont
\usepackage{amssymb}
\usepackage{tabularx}
\usepackage{float}
\usepackage{algorithm}
\usepackage{algpseudocode}
\usepackage{tikz}
\usetikzlibrary{arrows.meta}
\title{Learning How to Ask: Closing the User Information Gap through Multi-Turn Interactions}

\DeclareSymbolFont{extraup}{U}{zavm}{m}{n}
\DeclareMathSymbol{\vardiamond}{\mathalpha}{extraup}{87}
\DeclareMathSymbol{\varheart}{\mathalpha}{extraup}{86}
\newcommand{\aspace}{\hspace{0.25em}}

\newcommand{\usc}{$^{\varheart}$}

\author{%
Brihi Joshi\usc\aspace\aspace\aspace\aspace
\textbf{Yanchen Liu}\usc\aspace\aspace\aspace\aspace
\textbf{Rik Koncel Kedziorski}\aspace\aspace\aspace\aspace
\textbf{Xiang Ren}\textsuperscript{*}\usc\aspace\aspace\aspace\aspace
\textbf{Swabha Swayamdipta}\textsuperscript{*}\usc \\
\usc University of Southern California \aspace \\
\texttt{brihijos@usc.edu} \\
{\small \textsuperscript{*}Equal advising}
}
\newcommand{\draftcomment}[1]{#1}
\renewcommand{\draftcomment}[1]{}
\newcommand{\method}{\textsc{BluePen}\xspace}
\newcommand{\exrec}{\textsc{ExercisePred}\xspace}
\newcommand{\mediq}{\textsc{MediQ}\xspace}
\newcommand{\amazon}{\textsc{BookRec}\xspace}

\newcommand{\eg}{e.g.\xspace}
\newcommand{\qwensevenb}{Qwen2.5-7B-Instruct\xspace}
\newcommand{\qwentwentysevenb}{Qwen3.8-27B\xspace}
\newcommand{\zeroshot}{\textsc{Prompted}\xspace}
\newcommand{\zeroshotprofile}{\textsc{Prompted w/ Profile}\xspace}
\newcommand{\selfrefine}{\textsc{Prompted Self-Refine}\xspace}
\newcommand{\sft}{\textsc{SFT}\xspace}
\newcommand{\dpo}{\textsc{DPO}\xspace}
\newcommand{\grpo}{\textsc{GRPO}\xspace}
\newcommand{\offpolicysdpo}{\textsc{Off-policy SDPO}\xspace}
\newcommand{\oracle}{\textsc{Oracle}\xspace}

\newcommand{\brihi}[1]{\draftcomment{{\color{blue} [{\bf Brihi}: #1]}}}

\newcommand{\swabha}[1]{\draftcomment{{\color{orange} [{\bf Swabha}: #1]}}}

\iclrfinalcopy % Uncomment for camera-ready version, but NOT for submission.
\begin{document}
% Hide main-paper entries from the appendix table of contents.
\addtocontents{toc}{\protect\setcounter{tocdepth}{-1}}

\maketitle

\vspace{-0.3in}
{\centering
\href{https://brihijoshi.github.io/bluepen/}{\textcolor[HTML]{2878A5}{brihijoshi.github.io/bluepen/\,\ensuremath{\nearrow}}}\par
}
\vspace{1.0ex}

\begin{abstract}
Personalization methods often assume access to profiles or interaction histories for known users.
We investigate how effectively task-relevant information can be extracted from \textit{new users} via \textit{interaction}. 
Typically, the strength of such interactions is measured by the final task outcome.
However, task outcome is an insufficient measure of interaction quality for two reasons: (a) it provides only macro feedback on the interaction as a whole, but not on individual questions, and (b) it does not indicate if further questioning would have helped.
We introduce \method, a framework to learn what to ask to gain previously unknown task-relevant information, and to learn when to stop when further questioning offers little benefit.
During training, privileged user information %(hidden from the model during interaction) 
helps the model critique its questions for missing information or repetition.
The model learns from these critiques through self-distillation.
At inference time, the model interacts with new users without access to privileged information about them or to question-level critiques.
We train \method with user simulators exhibiting varied conversational behaviors on three tasks: exercise prediction, medical question answering, and book recommendation.
Compared with the strongest baseline for each task, \method increases the probability assigned to the correct exercise strategy from 70.45\% to 74.66\%, the probability assigned to the correct medical answer from 51.93\% to 59.35\%, and book-recommendation HIT@1 from 27.74\% to 29.38\%, all without increasing the number of turns.% \method improves downstream task performance by 5.9-14.3\% relative to the strongest baseline for each task. 
\swabha{i don't like reporting relative improvements. For eg, it is a 100\% relative improvement when system performance changes from 1\% to 2\%, even though those numbers are very low. can you provide the actual numbers?}\brihi{agreed, athough every dataset metric is different, so it gets super verbose. But I added the prev sentence I had}
We observe that the questions generated by \method are more diverse and shorter than \grpo, and lead to better book rating predictions on a pilot study with real users, without affecting the length of  interaction.

\end{abstract}

\section{Introduction}
\begin{figure}
    \centering
    \includegraphics[width=0.99\linewidth]{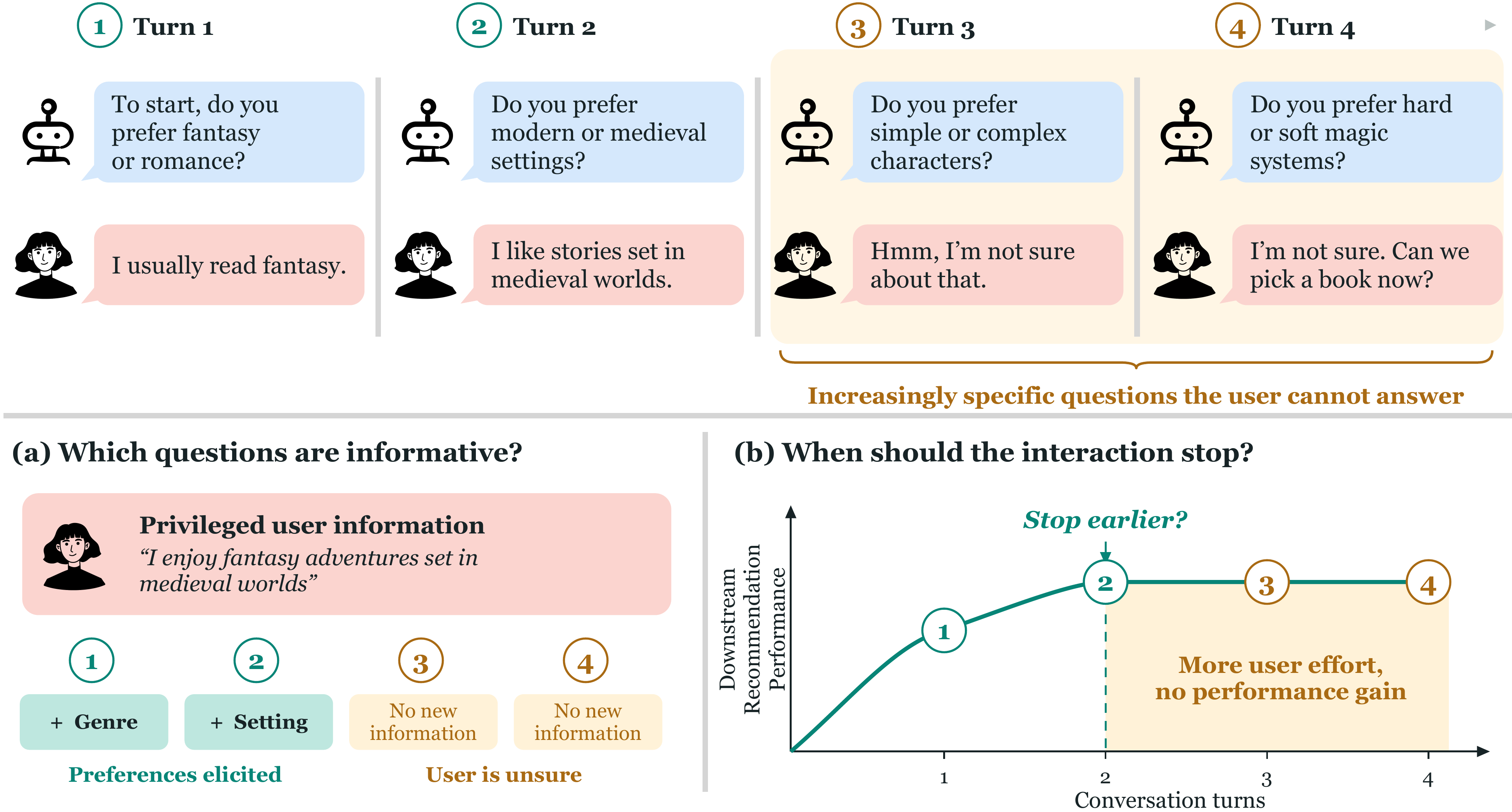}
    \caption{In this illustrative book-preference conversation, early questions uncover useful preferences, while later questions add user effort without eliciting new information. (a) Privileged user information helps assess which questions are informative. (b) Further questioning need not improve downstream recommendation performance.}
    \label{fig:pitch}
    % \vspace{-1cm}
\end{figure}

% 1. more baselines methods like: CAPE, CollabLLM, Value of Info 
% 2. more models for training and eval (frontier)
% 3. more datasets?
% 4. User study larger??
Personalization is often framed as a static problem: for a \textit{known user}, given a user profile, interaction history, or set of stated preferences, a system produces an output tailored to that user~\citep{salemi-etal-2024-lamp,Kirk2024,zhang2026recenteringhumansllmpersonalization}.
% For new users interacting with a system, \brihi{add work where we wait for preferences to emerge over time}\swabha{not sure what this is or why it is necessary here. The only distinction needed is static vs. dynamic for new users whose preferences are not already known...}.
For new users, however, information relevant to the task is typically unavailable.
Prior work addresses missing information by synthesizing profile attributes \citep{ryan-etal-2025-synthesizeme,balepur-etal-2025-whose,joshi2025improving} or by learning domain-specific profile structures from large corpora or historical interaction data \citep{bose2026coldstart, li2026prefdisco}, but these approaches may still leave task-relevant preferences of an individual user unknown.
% \xiang{what about methods that learn user prototypes from historic data.}
% \michael{might need to fully unabbreviate for the first time} 
% \xiang{I think we should mention the trade-off of this alternative is that we need to consume new user's attention/bandwidth as compared to the above ``offline" methods.} 
An alternative is to elicit this information directly through a multi-turn interaction, in which the model asks questions and the user provides answers~\citep{bose2026coldstart,zhang2026effectivestructuredcontextmodeling}.
Eliciting user information through interaction requires balancing the potential benefit of each question against the effort required to answer it.
Consider learning a new user's reading preferences to recommend a book (\Cref{fig:pitch}): the model must ask questions that uncover useful preferences and stop when further questioning is unlikely to improve the recommendation.
Training a multi-turn interaction model for such a task typically relies on the quality of the final book recommendation~\citep{shani2024multiturn}.
However, this comes with two drawbacks. 
First, the final recommendation is a feedback on the interaction as a whole, but does not directly indicate \textit{which} questions uncovered important reading preferences.
A single bad question could possibly annoy a user or also lead the model down a path of bad questions~\citep{montes2025frustration, choudhury2026bedllm}.
Prior work selects informative questions using explicit models of user preferences~\citep{bose2026coldstart, choudhury2026bedllm}, which may not always be available or estimates their usefulness by simulating possible continuations of the conversation~\citep{wu2025collabllm}, which can be computationally expensive. 
Second, the final recommendation does not provide any feedback on the length of the interaction for any given user. 
% \brihi{can vary for different users.}\swabha{to me that's not the big problem, it's that the final rec doesn't tell you what the appropriate length should be, there is a subtle difference}
% Second, the model must learn \textit{when} it has gathered enough information to end the interaction. 
One reader may volunteer several book preferences in a single response, while another may require targeted follow-ups.
Stopping too early could leave important preferences unresolved, whereas continuing for too long increases the reader's cognitive load without necessarily improving the recommendation.
Prior work uses a fixed interaction budget~\citep{li2026prefdisco}, which does not adapt to different users, or explicitly estimates whether the expected benefit of another question outweighs its cost to the user~\citep{dong-etal-2026-value}, which could be hard to evaluate. 
\swabha{somewhat difficult to prove argument against prior work}\brihi{for this, i need to run a baseline with dong et. al work, will do that after arxiv!}

To address these challenges, we introduce \method\footnote{``Blue Pen” or Blue Pencil-ing refers to the traditional copy-editing practice where editors marked private feedback on journalist and interviewers' copy in a light blue that did not register on early photocopiers or photographic film scans.}, a training framework that combines self-distillation with outcome-based reinforcement learning to learn what to ask and when to stop (\Cref{sec:method}).
% an outcome-based reinforcement learning framework that leverages self-distillation to teach a model how to ask questions to elicit user information, and when to stop interacting with the user.
% \xiang{Good to follow with one sentence that give the conceptual idea of the method: Use self-distillation to teach model when to ask what as well as when to stop asking.}
% training framework that combines self-distillation of question-level critiques with outcome-based reinforcement learning.
% outcome-based reinforcement learning with self-distillation of question-level critiques.
% \xiang{The technical ideas aren't clearly connected back to how they address the above challenges.}
% \michael{Maybe uyse this sentence to explain how training data is curated briefly rather than explaining the test/eval framework (since this is ust standard ttrain/test procedure)?}. 
% \michael{I'm a littel confused by this. Maybe it's elaborated more in method section, but the wording is just kinda hard for me to parse?}. A
To provide feedback on individual questions, we train a model to review each completed conversation with access to privileged user information, i.e., information about the user that was hidden from the model during the interaction.
% This context helps it identify useful information that its questions missed, while the conversation reveals what was already elicited.
% \swabha{this sentence is too much detail for intro}\brihi{commented out, and make previous sentence better}
The model is instructed to critique each question and suggest improvements without disclosing hidden user-specific information.
% After each conversation, the same model uses the completed conversation and training-only gold user context---information about the user that is hidden from the model during interaction---to critique each question.
The same model then receives each critique as additional input and acts as a self-teacher, providing token-level guidance that we distill into the model
% Each critique then conditions the same model as a self-teacher
% , providing token-level guidance through self-distillation
\citep{hubotter2026selfdistillation,chen2026conversationllmsteachclose}. 
% This supplies question-level feedback without requiring a structured preference model or additional simulated continuations. 
Additionally, to determine the length of the interaction, the model generates multiple conversations with each simulated user, choosing at each turn whether to end the interaction or not.
To learn when the model has sufficient information, we jointly train with \grpo using downstream task performance and a penalty for overly long conversations, while learning an explicit stopping sequence that signals when the model decides to end the conversation.
% Comparing the outcomes of sampled conversations reinforces useful questioning and stopping decisions, allowing interaction length to adapt to the information gathered from each user. 
At inference time, the model interacts with unseen users without access to any privileged information.
% It is instructed to identify unhelpful, redundant, or poorly timed questions and suggest useful information to seek without revealing hidden user information.
% % \michael{Should thsi sentence actually go before the prior outcome based reward sentence? This is the novel contribution, not the otcome scoring right?} 
% Each critique then conditions the same model as a self-teacher, providing token-level guidance for the corresponding sampled question through self-distillation \citep{hubotter2026selfdistillation}.
% We jointly optimize this supervision with \grpo using a task-specific reward that reflects downstream performance and penalizes overly long conversations; stopping decisions are trained through this reward, not critique distillation.
% At inference time, the model interacts with unseen users using only the task input and conversation, without gold user context or critiques.
% \michael{if you need space, this could technically be cut. this clarification could be left to method section, but I do get the concern in case the reviewer immediately gets suspicilous about contamination or smth}

% \begin{figure}
%     \centering
%     \includegraphics[width=0.99\linewidth]{figures/pitch_figure.pdf}
%     \caption{\brihi{swabha: keep two conversations side by side, change example}
%     } 
%     \label{fig:pitch_figure}
%     % \vspace{-1cm}
% \end{figure}
We evaluate \method on three tasks with different forms of privileged user information: exercise strategy prediction from synthetic profiles (\exrec) \citep{wan2025enhancing}, medical question answering from case narratives (\mediq) \citep{li2024mediq}, and book recommendation from real users' review histories (\amazon) \citep{hou-etal-2026-bridging}.
% For scalable training and evaluation, we use frozen LLM user simulators instructed to ground their responses in the privileged information for each user.
We use user simulators instructed to ground their responses in privileged user information, while varying verbosity, information disclosure and attentiveness \citep{zhou2026mind} for scalable training and evaluation (\Cref{sec:preliminaries}). 
% \michael{I'm a little cofnused by this, just say diverse??} 
% We vary their verbosity, information disclosure, and attention span to expose the model to diverse interaction behaviors during both training and evaluation \citep{zhou2026mind}.
On unseen users, \method achieves the highest downstream scores among conversation-based methods across all three tasks, improving over the strongest baseline in each domain by 1.6--7.4 percentage points (\Cref{tab:main_results}).
% These baselines are \grpo for \exrec and \mediq, and \dpo for \amazon.
\method uses fewer conversation turns on \mediq and \amazon, and slightly more on \exrec.
The consistent gains over outcome-only \grpo suggest that question-level critique supervision complements task rewards when learning to elicit useful user information.

Beyond these benchmark results, our study identifies practical lessons for training multi-turn policies with simulated users, such as varying user behavior (\Cref{sec:discussion}).
% Overly cooperative simulators can reward catch-all questions that elicit nearly all privileged user information, allowing the model to stop without focused follow-up questions.
% This highlights the importance of grounding simulator responses and varying user behavior.
% \michael{Can this first takeawy be explained way more concisely?} 
% Our ablations also favor using privileged user information to generate question-level critiques rather than providing it directly to the self-teacher or generating a single critique for the entire conversation.
% \michael{Having trouble visualizing what this takeaway means. Can you be more specific about what qualities are better rather than just narrow?}
We present a pilot human study showing that conversations with \method support more accurate predictions of real users' book ratings than conversations with \grpo, providing initial evidence that the learned information-elicitation behavior transfers to real users (\Cref{sec:results}).
When user information is unavailable, learning how to acquire it becomes part of the personalization problem. 
Our findings suggest that question-level feedback and outcome-level reward\swabha{outcome-level reward?}\brihi{fixed}can jointly guide models toward more informative questions and appropriate stopping decisions.

\section{Training multi-turn interaction models with \method}
\label{sec:method}

% \brihi{resume from here, need to update method}

\begin{figure}
    \centering
    \includegraphics[width=0.99\linewidth]{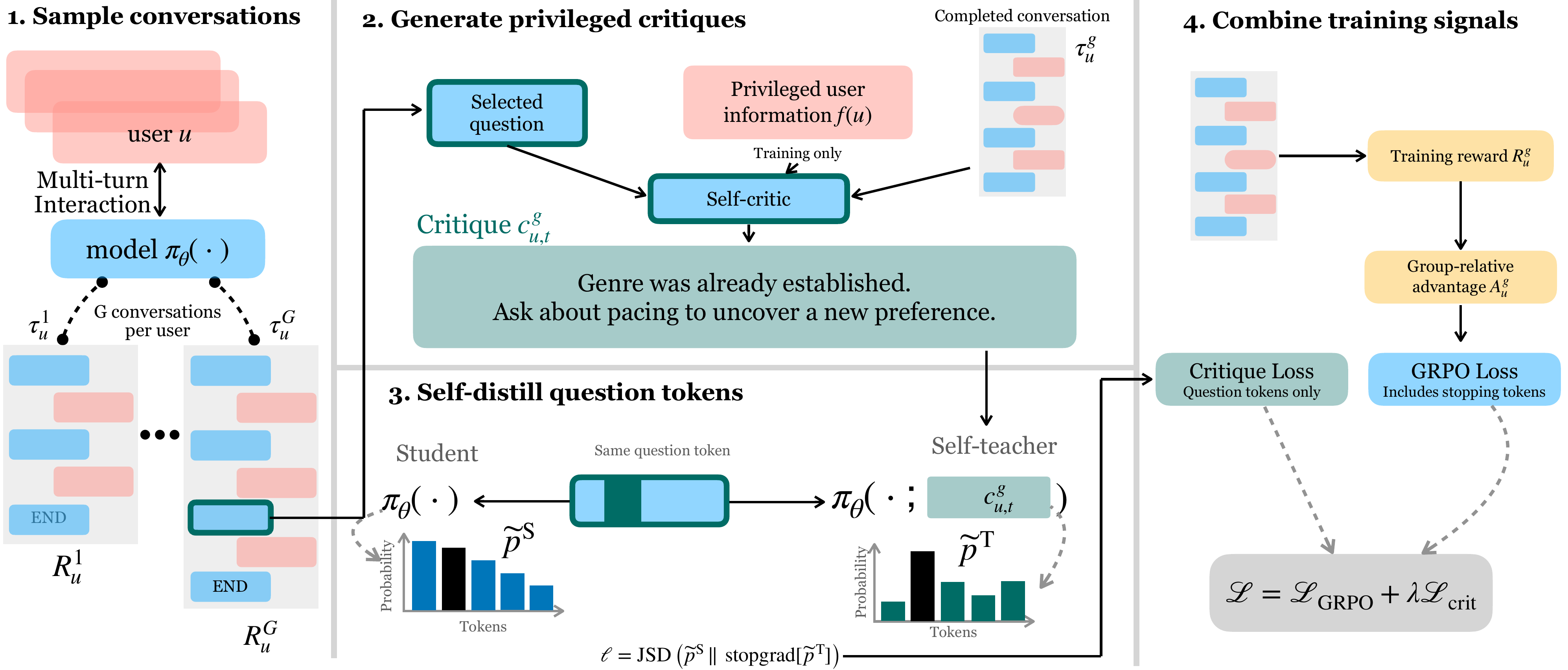}
    \caption{\method overview. During training, the model samples conversations, uses privileged user information and completed conversations to critique each question, and self-distills critique-conditioned token distributions. Training combines this token-level supervision with \grpo task rewards; stopping decisions are learned through \grpo.}
    \label{fig:method}
    % \vspace{-1cm}
\end{figure}

% \brihi{fix the intro para, also talk more about the framework name, and that this is training only}

\subsection{Interaction Protocol}
\label{sec:interaction_protocol}
% \brihi{mention privileged user information}
% \swabha{there's a lot of different notational variation, regular math for some, greek symbols for some, and calligraphic script for this one; consolidate. Anything user related could be suffixed with $u$}

% We study settings where a model knows little about the user at the start, and has to ask questions to learn enough to personalize \brihi{awkward sentence}.
% We consider each task instance to be a single.
Consider a user $u$ and a model $\pi_\theta$, parameterized by $\theta$
% \swabha{model $\pi$, parameterized by $\theta$?} 
engage in a multi-turn interaction.
$\pi_\theta$ receives instructions $x$ that guide the conversation, such as a task or domain description (complete instruction templates are provided in Appendix~\ref{app:prompts}).
% $\pi_\theta$ is initialized with instructions $x$, that guides the conversation, such as description of the task or domain.
Each user $u$ in the training pool is associated with task-specific \textit{privileged information} $f(u)$, such as preferences, demographics or interaction history. 
For example, in a book recommendation task, $x$ instructs the model to elicit the user's reading preferences that could guide the next recommended book, while $f(u)$ contains the user's past reading history, ratings and reviews.
The model must elicit information relevant to book recommendations through a multi-turn conversation with $u$, however, \textit{without} being provided $f(u)$ directly.

\paragraph{Turns.}
% At turn $t$, the observable conversation history is
% $
% h_t=(q_1,u_1,\ldots,q_{t-1},u_{t-1}). 
% $\swabha{$u_1$ seems like it is modifying the user, use something like $r^u_1 \ldots r^u_{t-1}$ for user responses}
At turn $t$, the model observes the conversation history with alternating model and user utterances, $h_t=(r_1^{\pi_\theta},r_1^u,\ldots,r_{t-1}^{\pi_\theta},r_{t-1}^u)$.
% , which is empty at the first turn
% Given this history, the model generates its next action:
% $
% a_t\sim\pi_\theta(\cdot\mid x,h_t,I_q),
% $
% where $I_q$ contains the instructions provided to the model\swabha{why the subscript $q$? Are the instructions based on the questions?}.
% If $a_t$ is a question, we denote it by $q_t$, and the user replies with $u_t$  (See \S\ref{sec:user_simulators}).
% Alternatively, the model may end the interaction by generating
% \texttt{[END\_OF\_CONVERSATION]}.\swabha{is there a third possible action?}
Conditioned on the history, the model is instructed to generate $r_t^{\pi_\theta}\sim\pi_\theta(\cdot\mid x,h_t)$. 
Each model turn is either a question, to which user $u$ replies with $r_t^u$, or the stop sequence \texttt{[END\_OF\_CONVERSATION]}, which ends the interaction.
The stop sequence must appear on its own; if it is combined with a question, we treat it as a protocol violation. 
% Further details of the protocol are in Appendix~\ref{app:interaction_protocol}.\swabha{this appendix can be moved here, it's just 2 sentences which are useful to understand here. The task related bit from the appendix could move to the task section in the main paper.}
% \paragraph{Stopping Criteria.}\swabha{strange placement after talking about \texttt{[END\_OF\_CONVERSATION]} in the previous paragraph. Rewrite to combine.}
Unlike prior work that fixes the number of interaction turns or a token budget when training multi-turn policies~\citep{bose2026coldstart,wan2025enhancing}, we allow $\pi_\theta$ to decide when to stop.
The model determines the interaction length, subject to a maximum of 20 question--response pairs.
Responses expressing uncertainty, such as ``I don't know,'' still count toward this limit.
% Reaching this limit ends the interaction without a voluntary stopping decision.
If the interaction contains $Q$ question--response pairs, we denote the completed conversation by $\tau=(r_1^{\pi_\theta},r_1^u,\ldots,r_Q^{\pi_\theta},r_Q^u)$, excluding the stop sequence.
% A conversation ends when the model generates \texttt{[END\_OF\_CONVERSATION]} or after 20 answered questions.
% If the interaction ends after $T$ answered questions, the completed
% conversation is
% $
% \tau=(q_1,u_1,\ldots,q_T,u_T), \qquad T\leq 20.
% $
% \swabha{that last constraint is oddly formatted, write in words and include equation inline.}
\paragraph{Downstream Personalization Task.}
After the interaction, we evaluate whether the information elicited from the conversation supports a downstream personalization task $\mathcal{T}$.
A frozen downstream evaluator $E_{\mathcal T}$ uses the completed conversation $\tau$ and any additional task inputs to produce a task-specific prediction, without direct access to $f(u)$ or the ground-truth target.
We score this prediction against the ground-truth target to obtain $s_{\mathcal{T}}(\tau)\in[0,1]$.
% \swabha{this is an important detail, and maybe this model needs its own notation, with inputs and outputs.} \brihi{added $E_{\mathcal T}$ here, + also changed in the dataset sections for individual evaluators}
For example, in book recommendation, the evaluator uses the conversation and candidate-book descriptions to rank the books, and the score reflects how highly it ranks books the user liked but that were held out from the reading history used during the interaction. 

\subsection{\method}
\label{sec:critiquing_questions}
\label{sec:learning_from_critiques}

% \brihi{mention that this is just training, evaluation would be based on the interatcion protocol described bove.}
% For each task instance $(x_g,c_g,y_g)$, let $x_g$ be the task-visible input, $c_g$ the hidden user context, and $y_g$ the downstream target. 
% For each user $u$, we begin by sampling a group of $G$\swabha{how is the grouping done?} multi-turn conversations, $\tau^{1},\ldots,\tau^{G}$, with the current state of the model $\pi_{\theta}$.\swabha{how is the state being denoted? there is no notation to show that $\pi_{\theta}$ is different at the beginning and end of learning.}
% Behavioral controls for a user are kept consistent across the group, and are randomly sampled for different users.
% using the same simulator controls. When asking question $q_{g,i,t}$ in conversation $\tau_{g,i}$, the interviewer observes only $x_g$ and the history $h_{g,i,t}$, never $c_g$.
% Because $c_g$ is the private context used to ground the user simulator, it remains available to the training procedure after the conversation has been collected.
At training step $j$, we sample a batch of users $\mathcal B$ and generate $G$ separate multi-turn conversations with each user $u$, forming the group $\tau_u^1,\ldots,\tau_u^G$. 
Each conversation starts with an empty conversation history.
% Each conversation starts with an empty history and uses the same instructions $x$.
% During training, a user simulator
% A user simulator representing $u$ responds using $f(u)$, while the model receives only the instructions and conversation history (more details on user simulators and their design are in \Cref{sec:user_simulators}).
In our setup, a user simulator responds on behalf of $u$ using $f(u)$; we describe its design in \Cref{sec:user_simulators}.
All conversations are generated using $\pi_{\theta^{(j)}}$, where $\theta^{(j)}$ denotes the model parameters before the update.
After collecting these conversations, we use the same model to generate the critiques and self-teacher distributions described below, then jointly optimize critique distillation and downstream task rewards to obtain $\theta^{(j+1)}$. 
\Cref{alg:method} summarizes training. 
During inference, the trained model follows the interaction protocol in \Cref{sec:interaction_protocol}, without privileged information, critiques, or teacher calls.
Below, we write $\theta$ for the parameters being optimized, initialized to $\theta^{(j)}$ at each step.
% For readability, we omit the training-step index in the following descriptions.

\paragraph{Generating privileged critiques.} 
After collecting the batch of conversations, the same model $\pi_\theta$ acts as a \textit{self-critic}.
For each question in conversation $\tau_u^g$, the \textit{self-critic} generates a natural-language critique $c_{u,t}^g$ using the completed conversation and privileged user information $f(u)$.
The completed conversation provides hindsight about the question's consequences~\citep{buening2026aligning}, while $f(u)$ provides information that was hidden from the model during the interaction. 
% For each conversation in the group, $\tau^{g}$ , the same model $\pi_{\theta}$ acts as a \textit{self-critic} and provides a critique, $f_{t}^{g}$ for each model turn, $q_t^g$.
% In order to provide this critique, the self-critic also has access to the entire conversation $\tau$ (including future turns of user and model interactions, similar to \cite{buening2026aligning}) and gold user context for that user $c$.
% The self-critic is then instructed to highlight questions that are unhelpful, redundant or poorly timed\swabha{are you asking it to do a 3 way classification task?}, as well as using attributes from the gold user context to suggest possible questions that could elicit useful information from the user.
% However, the self-critic is instructed \textit{not} to reveal the gold user context itself; in initial experiments, we observe that access to the gold user context hinders the \textit{information seeking} ability of the model (\Cref{sec:discussion}).
% \swabha{when exactly is the critic function of the model activated - my guess is during training after a batch of generations? this is crucial..}
The critique explains how the question could better elicit useful information, for example by avoiding repetition or pursuing a relevant preference in $f(u)$ that remains unexplored.
% These suggestions account for what the model knew when it asked the question. 
Additionally, the self-critic is instructed to suggest what information to seek without revealing hidden user-specific information in $f(u)$. 
% \brihi{add some qualitative examples of conversation snippets + critiques}
% reviews each question using $(x_g,\tau_{g,i},c_g,q_{g,i,t})$ and returns a short critique $f_{g,i,t}$. The completed conversation provides hindsight about the question's consequences~\citep{buening2026aligning}, while the hidden context identifies answerable information that was missed. The reviewer still judges the question using only what the interviewer knew when asking it. It may flag an unhelpful, redundant, compound, or poorly timed question and suggest a broad information category to pursue, but it may not reveal a hidden value or $y_g$. Thus, the raw privileged context informs the critique but is not passed directly to the teacher.
% \brihi{Add a reference here once the figure showing example critiques is available.}
% \brihi{add examples for qualitative ideas??}

\paragraph{Self-distilling privileged critiques into the model.}
% We self-distill each critique into the model~\citep{hubotter2026selfdistillation} by scoring every token in the corresponding sampled question under two contexts.
% The \emph{student}, which is the current model $\pi_{\theta}$, sees only the task input and observable conversation history.
% The \emph{self-teacher} uses the same model parameters but additionally sees the critique\swabha{but when does it generated the critique?}.
After generating the critiques, we use them to provide token-level supervision through self-distillation~\citep{hubotter2026selfdistillation}. 
Following on-policy self-distillation~\citep{zhao2026selfdistilled}, the same model serves as both the \textit{student} and the \textit{self-teacher}, with shared parameters but different conditioning contexts. 
The student receives the original instructions and conversation history, while the self-teacher additionally receives the corresponding critique $c_{u,t}^g$, but not the privileged user information $f(u)$.

% For token $k$ in question $q_t^g$, the two distributions are

% \[
% \begin{aligned}
% p^{\mathrm{S},g}_{t,k}
% &= \pi_{\theta}\!\left(\cdot \mid x,h^{g}_{t},q^{g}_{t,<k}\right),\\
% p^{\mathrm{T},g}_{t,k}
% &= \pi_{\theta}\!\left(\cdot \mid x,h^{g}_{t},f^{g}_{t},q^{g}_{t,<k}\right).
% \end{aligned}
% \]
% \swabha{i'd swap f and q in the last eqn, easier to read.}
% \brihi{simplify equation with current termimonolu}

For each token position $k$ in the sampled question $r_{u,t}^{\pi_\theta,g}$, both evaluate the next-token distribution given the same sampled prefix:
\begin{equation}
\label{eq:distillation_distributions}
\begin{aligned}
p^{\mathrm{S},g}_{u,t,k}
&= \pi_\theta\left(
\cdot \mid x,h_{u,t}^g,r_{u,t,<k}^{\pi_\theta,g}
\right),\\
p^{\mathrm{T},g}_{u,t,k}
&= \pi_\theta\left(
\cdot \mid x,h_{u,t}^g,c_{u,t}^g,r_{u,t,<k}^{\pi_\theta,g}
\right).
\end{aligned}
\end{equation}

Here, $h_{u,t}^g$ is the history before turn $t$ in conversation $\tau_u^g$, and $r_{u,t,<k}^{\pi_\theta,g}$ contains the question tokens preceding position $k$. 
We evaluate the original sampled questions rather than generating replacements.
% The teacher receives neither the hidden context nor the downstream target. 
% We score the student's sampled tokens rather than generating a replacement question, and treat the self-teacher distribution as a stop-gradient target\swabha{a little confusing, what exactly is the stop gradient target? is the teacher model an older snapshot of the student, or some kind of moving average? if they are identical, you cannot do stop gradient? at any rate, mention the two copies of the model.} \brihi{using j as a iteration notation to help clarify stop gradient}.
Both distributions are evaluated at $\theta^{(j)}$, but the teacher probabilities are held fixed during the update and gradients flow only through the student computation. 
The teacher targets are recomputed from the updated model on the next batch.

To reduce the memory required to store teacher distributions, we use a top-$K$ approximation with an additional category for the remaining probability mass, following ~\citet{hubotter2026selfdistillation}.
At each position, we retain the teacher's $K$ most probable tokens and combine the probabilities of all other tokens into a single \textit{tail probability}. 
We construct the student distribution over those same teacher-selected tokens, with its own tail probability. The resulting distributions, denoted by $\widetilde p^{\mathrm{S},g}_{u,t,k}$ and $\widetilde p^{\mathrm{T},g}_{u,t,k}$, each contain $K+1$ entries that sum to one. 
We use $K=64$.

% At each position, we retain the self-teacher’s top-$K$ tokens and combine its remaining probability mass into a tail bucket\swabha{why this design decision? is it following prior work, and if so which ones?} \brihi{added SDPO citation}. We collect the student’s probabilities for those same $K$ tokens and similarly combine its remaining mass into a tail bucket.
% Let $\widetilde p^{\mathrm{S},g}_{t,k}$ and $\widetilde p^{\mathrm{T},g}_{t,k}$ denote the resulting distributions.
The distillation loss at each question-token position is
\begin{equation}
\label{eq:critique_token_loss}
\ell^{g}_{u,t,k}
=
\operatorname{JSD}\!\left(
    \widetilde p^{\mathrm{S},g}_{u,t,k}
    ||
    \operatorname{stopgrad}\!\left[
        \widetilde p^{\mathrm{T},g}_{u,t,k}
    \right]
\right),
\end{equation}
where $\operatorname{JSD}$ is the Jensen--Shannon divergence and $\operatorname{stopgrad}$ treats the teacher probabilities as fixed targets.
% Thus, although one critique is generated per question turn, it yields dense supervision through a separate teacher distribution and loss at every token position in that question.
Thus, each question-level critique provides dense supervision through a separate distribution and loss at every token position.
% Let $\mathcal Q^g$ denote the question turns in rollout $\tau^g$.
% We average the token-level losses first within each question, then across questions, and finally across the $G$ rollouts:
Let $Q_u^g$ denote the number of question--response pairs in $\tau_u^g$, and $|r_{u,t}^{\pi_\theta,g}|$ the number of tokens in its $t$-th question. We average token losses within each question, across questions within each conversation, across conversations for each user, and across users in the batch:
\begin{equation}
\label{eq:critique_loss}
\mathcal L_{\mathrm{crit}}
=
\frac{1}{|\mathcal B|}
\sum_{u\in\mathcal B}
\frac{1}{G}
\sum_{g=1}^{G}
\frac{1}{Q_u^g}
\sum_{t=1}^{Q_u^g}
\frac{1}{|r_{u,t}^{\pi_\theta,g}|}
\sum_{k=1}^{|r_{u,t}^{\pi_\theta,g}|}
\ell^g_{u,t,k}.
\end{equation}
This normalization prevents longer questions or conversations from receiving greater weight solely because of their length. Only question tokens contribute; prompts, user responses, and the stopping sequence are excluded. This expression assumes nonempty conversations with teacher targets for every question; Appendix~\ref{app:method_details} describes empty conversations and failed calls.
% This normalization prevents longer questions or conversations from receiving more weight solely because they contain more tokens or turns.
% User responses, prompts, and \texttt{[END\_OF\_CONVERSATION]} tokens are masked.

\begin{algorithm}[t]
\caption{Training with \method}
\label{alg:method}
\begin{algorithmic}[1]
\Require Initial parameters $\theta^{(0)}$; training users $\mathcal U$;
instructions $x$; training steps $J$; group size $G$;
top-$K$ size $K$; critique weight $\lambda$
\Ensure Trained model $\pi_{\theta^{(J)}}$
\For{$j=0,\ldots,J-1$}
    \State $\theta \gets \theta^{(j)}$; sample batch $\mathcal B$ from $\mathcal U$
    \For{$u\in\mathcal B$}
        \State $\tau_u^1,\ldots,\tau_u^G \gets G$ independent conversations
\Statex \hspace{\algorithmicindent}\hspace{\algorithmicindent}
        between $\pi_\theta$ and the simulator for $u$
        \For{$g=1,\ldots,G$}
            \State $R_u^g \gets s_{\mathcal T}(\tau_u^g)$ with reward shaping
            \For{each question $r_{u,t}^{\pi_\theta,g}$}
                \State $c_{u,t}^g \sim \pi_\theta\!\left(
                \cdot\mid x,\tau_u^g,f(u),r_{u,t}^{\pi_\theta,g}\right)$
                \State $\{p^{\mathrm S,g}_{u,t,k},p^{\mathrm T,g}_{u,t,k}\}_k
                \gets$ ~\Cref{eq:distillation_distributions}
                \State $\{\widetilde p^{\mathrm S,g}_{u,t,k},
                \widetilde p^{\mathrm T,g}_{u,t,k}\}_k
                \gets$ teacher top-$K$ tokens and respective tails
                \State $\{\ell^g_{u,t,k}\}_k
                \gets$ ~\Cref{eq:critique_token_loss}
            \EndFor
        \EndFor
        \State $\{A_u^g\}_{g=1}^G \gets$ ~\Cref{eq:grpo_advantage}
    \EndFor
    \State $\mathcal L_{\mathrm{GRPO}}\gets$ policy loss using $\{A_u^g\}$
    \Comment{Includes stopping tokens}
    \State $\mathcal L_{\mathrm{crit}}\gets$ ~\Cref{eq:critique_loss}
    \State $\mathcal L\gets\mathcal L_{\mathrm{GRPO}}
    +\lambda\mathcal L_{\mathrm{crit}}$
    \State $\theta^{(j+1)}\gets
    \operatorname{OptimizerStep}\!\left(
    \theta^{(j)},\left.\nabla_\theta\mathcal L
    \right|_{\theta=\theta^{(j)}}\right)$
\EndFor
\State \Return $\pi_{\theta^{(J)}}$
\end{algorithmic}
\end{algorithm}

\paragraph{Combining critique feedback with task rewards.}
Question-level critiques guide how the model seeks information, but do not indicate whether the completed conversation supports the downstream task or whether the model stopped appropriately.
We therefore jointly optimize critique distillation with \grpo, which uses a task-specific reward for each completed conversation.
For each conversation $\tau_u^g$, we obtain a training reward $R_u^g$ from its downstream score $s_{\mathcal T}(\tau_u^g)$, applying the length penalties and protocol-violation handling in \S\ref{sec:training_details}. We compare rewards within each user's group:
\begin{equation}
\label{eq:grpo_advantage}
\overline R_u = \frac{1}{G}\sum_{g=1}^{G}R_u^g,
\qquad
A_u^g =
\frac{R_u^g-\overline{R}_u}
{\operatorname{std}(R_u^1,\ldots,R_u^G)+\epsilon},
\end{equation}
where $\epsilon>0$ ensures numerical stability. 
The advantage $A_u^g$ indicates whether a conversation received a higher or lower reward than the others generated for user $u$. 
The \grpo objective applies this advantage to each generated model token, including the stopping sequence, while masking prompts and user responses. 
Although the stopping sequence is excluded from $\tau_u^g$ for downstream scoring, its generated tokens are retained for the \grpo loss.
Unlike critique distillation, which provides a separate teacher distribution at each question-token position, \grpo uses the same conversation-level advantage across these tokens.
We combine the two training signals using the additive objective
\begin{equation}
\label{eq:joint_loss}
\mathcal L
=
\mathcal L_{\mathrm{GRPO}}
+
\lambda\,\mathcal L_{\mathrm{crit}}.
\end{equation}
Following the relative weighting used to combine \grpo and self-distillation in prior work~\citep{hubotter2026selfdistillation}, we set $\lambda=0.1$.
% Both losses are normalized separately before they are combined, so $\lambda$ controls the relative scale of the critique loss. 
% rather than defining a convex mixture.
The losses are normalized separately before combination, and the critique loss does not modify the task rewards or group-relative advantages. 
% The critique loss does not alter the task rewards or \grpo advantages.
% Conversation-stop tokens are excluded from this critique-based loss, so the stopping policy is learned through \grpo.
% All conversations, critiques, and teacher distributions are generated with the same pre-update version of the model, and the two losses are combined in a single optimizer update.
Stopping tokens contribute only to $\mathcal L_{\mathrm{GRPO}}$. All conversations, critiques, and teacher targets are obtained using the pre-update parameters $\theta^{(j)}$, and a single update on the combined objective produces $\theta^{(j+1)}$.
Further details are in Appendix~\ref{app:method_details}.

% \paragraph{Single-snapshot training.}
% The interviewer, reviewer, and teacher share the same pre-update policy snapshot, and we take one optimizer step on the joint objective. At inference time, only the interviewer is retained; it receives no hidden context, critiques, or teacher calls.

\section{Simulation and Evaluation}
\label{sec:preliminaries}
In this section, we describe the user simulators used for training and simulated evaluation, and introduce the downstream tasks.

\subsection{User Simulators}
\label{sec:user_simulators}
% \brihi{Add why are user simulators important for training?}
% \brihi{Cite older papers that also use sims for training}
Collecting repeated interactions with real users for training is costly and time-consuming, so we use frozen LLMs as \textit{user simulators}~\citep{wu2025collabllm,suh2026quantifyingutilityusersimulators}.
% \brihi{cite user sims used in training pipeline}.
A useful user simulator must satisfy two requirements: its responses should remain grounded in the user information $f(u)$~\citep{wu2026humanlm}, and it should represent variation in how users respond to questions and disclose information~\citep{zhou2026mind}.
% We use frozen language models to instantiate the user side of the interaction. A useful simulator must satisfy two competing requirements: it must remain grounded in the hidden state of a particular task instance, while also representing variation in how real users understand questions and disclose information. Without such variation, an interviewer can overfit to an unrealistically cooperative user---for example, by asking one broad compound question and receiving every relevant fact at once. We therefore separate the simulator's private context from three explicit behavioral controls.
\subsubsection{Simulator Context}
\label{sec:simulator_context}

Let $\pi_\psi$ denote the user simulator, with frozen parameters $\psi$. 
It receives the user information $f(u)$, while the model $\pi_\theta$ must elicit information relevant to the downstream task through conversation (\Cref{sec:interaction_protocol}).
When the model asks a question $r_t^{\pi_\theta}$, the simulator returns a response
\[
r_t^u\sim \pi_\psi\left(\cdot\mid f(u),h_t,r_t^{\pi_\theta},I_u\right),
\]
where $I_u$ contains the simulator instructions, including behavioral controls described below.
The simulator is instructed to answer using information supported by $f(u)$, and to express uncertainty or abstain when the context does not support an answer.
% \brihi{can this be better explained?}
% r has access to neither $c$ nor the simulator's private reasoning.
\subsubsection{Behavioral Controls}
\label{sec:behavioral_controls}

We observe that overly cooperative simulators can reveal extensive user information in response to a single broad question (\Cref{sec:discussion}). 
Such behavior does not capture the variation in how users respond and can allow the model to obtain all information from the simulated user without the need of follow-up interactions.
Motivated by differences between real and simulated user behavior~\citep{zhou2026mind}, we introduce three controls: verbosity, information disclosure, and attention span.
Verbosity controls how extensively information is expressed, disclosure controls how much information is revealed, and attention span controls which requests within a compound question are addressed.
For each user $u$ in a training group, we assign a control vector $b_u=(b_{u,\mathrm{verbosity}},b_{u,\mathrm{info}},b_{u,\mathrm{attention}})$, with each component in $\{0,1,2,3\}$.
The simulator instructions $I_u$ specify these controls alongside the user context $f(u)$.
These behavioural controls remain fixed across turns and across the $G$ conversations sampled for the same user in that group while training \method, and vary across different users and induce variation in response behavior; their exact formulations are in \Cref{app:behavioral_controls}.
% The examples below illustrate each control while the other two are permissive.
% We assign each simulated user a control vector $b=(b_{\mathrm{len}},b_{\mathrm{share}},b_{\mathrm{read}})$, with each component in $\{0,1,2,3\}$. The three controls are resolved independently, and a response must satisfy their intersection. For example, a simulator that reads all parts of a question may still disclose only one fact when its sharing budget is low. During training, controls are sampled deterministically from the generation seed, prompt-group index, example identifier, and control name, and are fixed across all eight rollouts in the same GRPO group. This keeps the simulated-user conditions constant for group-relative comparisons while exposing the policy to diverse behaviors across groups. The examples below isolate one control at a time by assuming the other two are permissive.
\paragraph{Verbosity.}
This control varies how concisely or expansively the simulated user phrases a response, independently of which facts they disclose. 
We use four levels ranging from terse replies to more elaborated responses.
For example, when asked \emph{“What do you enjoy about romance novels?”}, a low-verbosity user might answer \emph{“Fast pacing and strong characters,”} whereas a high-verbosity user might say \emph{“I tend to enjoy romance novels most when the plot moves quickly and the central characters are engaging and well developed.”} 
Both responses convey the same preferences but express them with different levels of detail.
% \paragraph{Response-length control.}
% \brihi{provide a simple way to explain this, add an example, and move the detail to the appendix}
% Let $W(u_t)$ be the number of words in a user simulator's utterance.
% The length level imposes
% \[
% W(u_t)\leq B_{\mathrm{verbosity}}(b_{\mathrm{verbosity}}),
% \qquad
% B_{\mathrm{verbosity}}=[10,20,45,80].
% \]
% For example, given $q_t$ \emph{“How does your knee pain affect exercise?”}, representative level-0 and level-3 responses are \emph{“Knee pain makes running difficult”} and \emph{“My knee pain is worst during running and other high-impact exercise, while ordinary walking is usually manageable and swimming is comfortable.”}
% The budgets are upper bounds: a response need not use every available word.
% \brihi{change example to be of book recommendation}
\paragraph{Information disclosure.}
In this control, we vary how much of the privileged user information the simulated user reveals in a single response.
We use four levels of disclosure, ranging from providing abstract, broad preferences to directly stating relevant information to the question.
For example, when asked \emph{“What kinds of books do you enjoy?”}, a low-disclosure user might answer \emph{“Mostly romance,”} whereas a high-disclosure user might say \emph{“I prefer fast-paced romance with strong characters, and I usually choose standalones over series.”}
Limiting disclosure is intended to prevent one broad question from revealing all relevant user information and encourage focused follow-up questions.
% In this control\brihi{is this the best way to speak here?}, we vary how much of the gold user context $c$ is the user simulator willing to provide in an utterance.
% \brihi{provide a simple way to explain this, add an example, and move the detail to the appendix}

% \brihi{move to appendix}
% Let $\mathcal F(c,q_t)$ be the grounded facts in $c$ that are directly relevant to the current question, and let $G(u_t;c)$ count distinct supported facts stated in the response.
% Sharing levels 0--3 permit, respectively, at most one coarse fact, one concrete fact, two concrete facts, or all directly needed grounded facts:
% \[
% G(u_t;c)\leq B_{\mathrm{info}}(b_{\mathrm{info}}),
% \qquad
% B_{\mathrm{info}}=[1_{\mathrm{coarse}},1_{\mathrm{concrete}},2_{\mathrm{concrete}},|\mathcal F(c,q_t)|].
% \]
% Suppose the context states that the user has knee pain, high-impact exercise aggravates it, and swimming is comfortable. In response to \emph{“What limitations do you have, and what activities work better?”}, the four levels may produce: \emph{“I have a physical limitation”}; \emph{“Knee pain limits high-impact exercise”}; \emph{“Knee pain limits running, but swimming is comfortable”}; and a response containing all three supported details. This control prevents the simulator from volunteering an entire profile in response to a minimally informative question.
% \brihi{change example to be in book recommendation}

\paragraph{Attention Span.}
In this control, we operationalize attention span by decomposing a question to sub-parts, and letting a user simulator select the subpart(s) it can respond to. 
At lower levels, the user simulator responds to only one request, sometimes vaguely; at higher levels, it addresses up to two requests or all requests.
For example, when asked \emph{“What genres do you enjoy, do you prefer series or standalones, and what pacing do you like?”}, a low-attention user might answer only \emph{“Mostly romance,”} whereas a high-attention user might respond \emph{“I enjoy romance, prefer standalones, and like fast-paced plots.”}

\subsection{Datasets}
\label{sec:datasets}

We evaluate \method across three tasks grounded in synthetic profiles, patient case narratives, and real reading histories. 
In each task, $\pi_\theta$ elicits information through conversation, and the frozen downstream evaluator $E_{\mathcal T}$ uses the completed conversation for downstream prediction. 
The scores below instantiate $s_{\mathcal T}(\tau)$ from \Cref{sec:interaction_protocol}.
More details on the datasets are provided in Appendix~\ref{app:datasets}.
% We instantiate the protocol in tasks where the information needed by a downstream decision is distributed across a hidden user profile, case description, or review-grounded preference state. The interviewer is not trained to emit the final recommendation or answer. Instead, its role is to transform initially unavailable context into an observable conversation from which a separate downstream system can make the decision. Our domains span a synthetic structured profile, a free-form medical case, and authentic histories from real Amazon users; the corresponding downstream outputs are a latent strategy type, a multiple-choice answer, and a ranked book recommendation.
\subsubsection{Exercise Strategy Prediction}
\label{sec:dataset_exrec}

\paragraph{Dataset details.}
Exercise Strategy Prediction (\exrec) is a synthetic task in which the model elicits user information to support prediction of an exercise strategy assigned by a predefined decision tree~\citep{wan2025enhancing}.
Each user has 20 synthetic profile attributes describing their demographics, health, and preferences. 
A frozen LLM converts these attributes into a backstory, which forms the user information $f(u)$ supplied to the simulator $\pi_\psi$.
Five attributes determine the user's path through the tree: socioeconomic status, physical limitation, personality, motivation, and preference for indoor or outdoor activities. 
The tree assigns one of eight exercise strategies as the ground-truth target.
% Therefore, the goal of the interacting model $\pi_\theta$ is to elicit the required attributes via conversation.
The instructions $x$ ask $\pi_\theta$ to elicit relevant user information; the model receives neither the backstory, the profile attributes, nor the decision tree.
% For example, if the user
% Ex Rec is a controlled personalization task adapted from the exercise-recommendation setting introduced with CURIO~\citep{wan2025curio}, in which an interviewer must uncover the user attributes needed to select an exercise-planning strategy. Each example contains a natural-language backstory and one of eight latent strategy types. The types are determined by five binary attributes: whether the user has a physical limitation, prefers outdoor activities, is extroverted, is motivated, and has low socioeconomic status. The interviewer observes neither the backstory nor these attribute labels; it must elicit relevant evidence through conversation. We use 800 fidelity-validated training users, a fixed 32-user checkpoint-monitoring set, and a fixed 200-user held-out evaluation set.
\paragraph{Evaluation.}
Following \citet{wan2025enhancing}, the frozen downstream evaluator infers each of the five binary attribute values from the completed conversation $\tau$, returning \texttt{True}, \texttt{False}, or \texttt{Unknown}.
We map these predictions to attribute probabilities, using fixed priors for unknown values, and multiply the corresponding branch probabilities along each tree path to obtain a strategy probability $\widetilde p(k\mid\tau)$ (Appendix~\ref{app:dataset_exrec}).
% A frozen evaluator reads only the completed observable conversation and independently classifies each strategy-critical attribute as \texttt{True}, \texttt{False}, or \texttt{Unknown}. 
% These outputs are mapped to attribute probabilities $p_j$; \texttt{Unknown} uses fixed priors of $0.25$, $0.40$, $0.40$, $0.50$, and $0.20$ for physical limitation, outdoor preference, extroversion, motivation, and low socioeconomic status, respectively. \brihi{add prev line in appendix for details}
The task score is the normalized probability assigned to the strategy $k^\star$ determined by the user's underlying profile:
$
s_{\exrec}(\tau)
=\frac{\widetilde p(k^\star\mid\tau)}
{\sum_{k'=1}^{8}\widetilde p(k'\mid\tau)}.
$
% where $k^{\star}$ represents the gold exercise strategy.
% using Bernouilli computation for the 5 attributes \brihi{find a better way to write this}.
% For each strategy type $k$, the scorer multiplies the Bernoulli factors required by that type:
% \[
% \widetilde p(k\mid\tau)
% =\prod_{j\in\mathcal A_k}
% p_j^{a_{k,j}}(1-p_j)^{1-a_{k,j}},
% \qquad
% r_{\mathrm{ExRec}}(\tau)
% =\frac{\widetilde p(k^\star\mid\tau)}
% {\sum_{k'}\widetilde p(k'\mid\tau)} ,
% \]
% where $\mathcal A_k$ contains the attributes relevant to type $k$, $a_{k,j}$ is its required value, and $k^\star$ is the ground-truth type. Hidden profile fields are used only to identify $k^\star$, never to infer attributes from the conversation.
% The reward is shaped to discourage unnecessarily long conversations. We subtract $0.02$ per turn after turn 12, capped at $0.16$, and $0.20$ when the 20-turn emergency cap is reached. Malformed sentinel use receives zero external task reward.

\subsubsection{Medical Question Answering}
\label{sec:dataset_mediq}

\paragraph{Dataset details.}
\mediq~\citep{li2024mediq} is a medical multiple-choice question-answering dataset. 
Each instance contains a patient case narrative, a question, answer options, and a gold answer.
% Unlike \exrec, each user has a different patient history and
In our setup, $x$ includes the medical question and shuffled answer options, which guide the model $\pi_\theta$ in deciding what to ask. 
The provided case narrative forms $f(u)$ and is supplied to the user simulator $\pi_\psi$, but is hidden from $\pi_\theta$. 
Unlike \exrec, both the question and the case information vary across users.
% MediQ~\citep{li2024mediq} casts medical multiple-choice question answering as an information-gathering problem. The interviewer receives the medical question and a shuffled presentation of its answer options, while a simulated triage nurse is grounded only in the hidden case context. The interviewer may use the options to decide what to ask, but it cannot diagnose the case, select an option, or imply facts that the nurse has not stated. From 2,345 available MediQ v2 training cases, we select a deterministic 800-case subset using seed 1234. We additionally use a fixed 32-case checkpoint monitor and a fixed 200-case held-out evaluation set. The interviewer and downstream evaluator receive independently shuffled option presentations so that option position cannot serve as a shared shortcut.
\paragraph{Evaluation.}
After the interaction, the frozen downstream evaluator receives the conversation $\tau$, the medical question, and independently shuffled answer options, without the case narrative or gold answer.
The evaluator returns a verbalized probability distribution over the options~\citep{zhang2026verbalizedsamplingmitigatemode}. 
Let $p(y\mid x,\tau)$ denote this distribution after normalization. 
The task score is the probability assigned to the gold answer $y^\star$:
$
s_{\mediq}(\tau)
=p(y^\star\mid x,\tau).
$
% A frozen evaluator receives the completed observable conversation, medical question, and its independently shuffled option presentation. Without being shown the gold answer, it returns a probability distribution over every displayed label. The trajectory reward is the normalized probability assigned to the remapped gold option:
% \[
% r_{\mathrm{MediQ}}(\tau)
% =p_{\mathrm{eval}}(y^\star\mid x,\tau).
% \]
% An evaluator output is valid only if it contains every presented label exactly once, contains no unknown labels, assigns finite values in $[0,1]$, and sums to one within a tolerance of $0.02$. Slight deviations within the tolerance are renormalized. Invalid outputs are retried and, if still invalid, treated as technical exclusions rather than reward zero. MediQ does not apply short-interview, long-interview, or emergency-cap penalties; malformed sentinel use and hard protocol violations each incur a $0.08$ charge.
\subsubsection{Amazon Book Recommendation}
\label{sec:dataset_amazon}
\paragraph{Dataset details.}
We construct \amazon from the Books category of the Amazon Reviews Corpus~\citep{hou-etal-2026-bridging}, using ratings, reviews, and book metadata to ground simulated readers~\citep{pan-etal-2025-benchmarks,wu2026humanlm}.
We retain 800 training users and 200 test users from an existing user-disjoint partition.
For each user, we hold out their ten latest highly rated distinct books. 
The user information $f(u)$ contains the ten most recent interactions strictly before the earliest held-out interaction, excluding all held-out works. 
It includes ratings, reviews, and associated book metadata.
The model $\pi_\theta$ receives only instructions $x$ to elicit reading preferences and the conversation history; it sees neither $f(u)$ nor the held-out books or recommendation candidates. 
Construction details are in Appendix~\ref{app:dataset_amazon}.
% Amazon is a real-user-grounded recommendation task constructed from the Books category of Amazon  '23~\citep{hou2024bridging}, using its book ratings, review text, and item metadata. We split by user, using deterministic seed 1234 to select 800 training users, a separate fixed 32-user checkpoint monitor, and 200 held-out test users. A favorable held-out positive is a book that the corresponding user rated at least four out of five. For each user, the interviewer conducts one adaptive conversation without a seeded first question. It receives only a generic preference-elicitation instruction and the observable conversation; neither the held-out books nor any evaluation candidates are visible during the interview.
% The completed conversation is evaluated externally on ten distinct ten-book candidate sets for the same user. Each set contains one favorable held-out positive and nine distractors. Candidate order is shuffled deterministically per user and set with seed 1234, and books are presented under temporary labels A--J with their titles and descriptions. The same conversation is reused across all ten sets, so success requires eliciting preferences that generalize beyond any single candidate slate.
\paragraph{Evaluation.}
Each held-out book defines one candidate set containing that gold book and nine distractors absent from the user's reading history. 
Distractors are matched by genre of the gold book and relative popularity.
Using this, we construct 10 evaluation sets of 10 books each, containing 100 distinct book in total, similar to the setup described in \cite{zhang2025instructrec}.
% The ten sets contain 100 distinct books in total.
The frozen downstream evaluator ranks each candidate set using the same completed conversation $\tau$ and the candidate descriptions, without access to the user's historical ratings or reviews. 
The task score is the mean reciprocal rank of the gold books across the ten sets:
$
s_{\amazon}(\tau)
=\frac{1}{10}\sum_{s=1}^{10}
\frac{1}{\operatorname{rank}_s(y_s^\star)},
$
where $y_s^\star$ is the gold book in candidate set $s$ and $\operatorname{rank}_s$ is its one-indexed rank. 
We use this score to construct the training reward and additionally report HIT@1, the fraction of candidate sets in which the gold book ranks first.
% HIT@1 is the Amazon metric shown in \Cref{tab:main_results}.
% \brihi{cite the recommender paper where they use this eval setup}

% A frozen external ranker receives only the completed observable conversation and one shuffled candidate set. It must return a complete ranking containing every temporary label exactly once. For set $s$, let $y_s^\star$ denote the favorable held-out positive and let $\operatorname{rank}_s(y_s^\star)$ be its one-indexed position. The raw trajectory reward is mean reciprocal rank across the ten sets,
% \[
% r_{\mathrm{Amazon}}(\tau)
% =\frac{1}{10}\sum_{s=1}^{10}
% \frac{1}{\operatorname{rank}_s(y_s^\star)}.
% \]
% Invalid rankings are retried and, if still invalid, treated as technical exclusions. Training uses this MRR as its only task component, with a $0.20$ charge when the 20-turn emergency cap is reached and a $0.08$ charge for malformed sentinel use or another hard protocol violation; there is no ordinary per-turn cost. Evaluation reports the unshaped user-level MRR, macro-averaged over test users.

\section{Experiments}
\label{sec:experiments}

\subsection{Baselines}
\label{sec:baselines}

% \brihi{Xiang: Why are these baselines? Any baselines for process rewards? make it clear in the problem, out of scope, budget of rollouts, baselines where there is a critique available, downstream reward + critic, any other baselines that use this PI, add them?, 
% Critique as a rubric-reward, some downstream rewards from the critic?, why not process reward? have an efficiency for rollout budget (FLOPs, forward computation, etc?), add in text and then think of adding an experiment for that}

We compare \method with zero-shot and trained methods that are most common for multi-turn training.
Every method uses \qwensevenb as its base model and follows the same stopping protocol, with a maximum of 20 question--response pairs.
Each method interacts with the same user simulator, with behavioral controls kept constant across methods during training and evaluation but varied across users.
We evaluate with five seeds, yielding five conversations per test user. For each run, we average scores and interaction lengths across test users, then report the mean and standard deviation of these run-level averages. For significance testing, we instead average scores across the five runs within each user and compare the paired user-level averages (Appendix~\ref{app:statistical_tests}).
Unlike the conversation-based methods, \oracle gives the frozen downstream evaluator direct access to the privileged user information $f(u)$, without an interaction with the user simulator.

\paragraph{Prompted Methods.}
We compare \qwensevenb in the following training-free settings: zero-shot prompting (\zeroshot), zero-shot prompting with a fixed structured profile template populated during the conversation (\zeroshotprofile)~\citep{li2026prefdisco}, and inference-time critique generation and refinement of model turns (\selfrefine)~\citep{madaan2023selfrefine}.
\selfrefine uses up to five refinement steps per model turn, with the model critiquing and revising its own response at inference time.
% \brihi{james: double check the number of iterations}

\paragraph{Offline Trained Methods.}
For each training user, we generate eight conversations with the model.
We select the conversation with the highest shaped training reward for Supervised Fine-tuning (\sft).
For Direct Preference Optimization (\dpo), we pair this selected conversation (`chosen') with each of the three conversations with the lowest shaped training rewards (`rejected').
Using the selected conversations, we also follow \citet{buening2026aligning} for off-policy self-distillation (\offpolicysdpo).
Each training example consists of the conversation history, the current model turn, and the subsequent user response.
The self-teacher additionally receives this observed user response as privileged information.

\paragraph{Online Trained Methods.}
We use Group Relative Policy Optimization (\grpo)~\citep{shao2024deepseekmath} as the only online trained baseline.
\citet{hubotter2026selfdistillation} propose SDPO with successful conversations supplied as in-context examples to the self-teacher. In our multi-turn experiments, this approach leads to immediate stopping or excessively long conversations; we discuss these observations in \Cref{sec:discussion}.

\subsection{Training details}
\label{sec:training_details}

% \brihi{modify according to the current method description, also talk about reward shaping/turn penalty}

We use \qwensevenb~\citep{qwen2024qwen25} as the base model to train on; for \method the same pre-update model also serves as the self-critic and the self-teacher. 
A frozen \qwentwentysevenb~\citep{qwen38} serves as the simulator and downstream evaluator.
For each dataset, we use 800 training instances and 200 held-out evaluation instances.

We train \method for $J=100$ updates, sampling a batch of $|\mathcal B|=8$ users and $G=8$ conversations per user at each update, yielding 64 conversations per batch.
Behavioral controls for user simulators remain fixed within each user's group.
Online training uses sampling temperature $0.7$, a limit of 128 generated tokens per model turn, and a separate rollout generation budget of 4096 tokens, with seed 1234.
\method and the \grpo baseline share these sampling settings and a learning rate of $5\times10^{-7}$.
The policy objective $\mathcal L_{\mathrm{GRPO}}$ includes a KL penalty relative to the fixed initial \qwensevenb model with coefficient $10^{-3}$ and an entropy bonus with coefficient $10^{-4}$.
Settings specific to offline and prompted methods are described in \S\ref{sec:baselines}; monitoring details are in Appendix~\ref{app:method_details}.

\begin{table*}[!t]
    \caption{\textbf{Downstream personalization performance and interaction length.} Score denotes the probability assigned to the gold exercise strategy for \exrec, the probability assigned to the gold answer for \mediq, and the fraction of candidate sets where the gold book is ranked first (HIT@1) for \amazon. Interaction length (Turns) counts question--response pairs, excluding the stopping sequence. Scores are multiplied by 100. We report means and standard deviations of user-averaged results across five evaluation runs. The best and second-best values in each column are \textbf{bolded} and \underline{underlined}, respectively, excluding the oracle; rankings use unrounded means. * represents methods that are significantly better ($p < 0.05$) than the best baseline.}
    \label{tab:main_results}
    \centering
    \small
    \setlength{\tabcolsep}{3pt}
    \renewcommand{\arraystretch}{1.1}
    \begin{tabularx}{\linewidth}{@{}>{\raggedright\arraybackslash}Xcccccc@{}}
        \toprule
        & \multicolumn{2}{c}{\textbf{\exrec}}
        & \multicolumn{2}{c}{\textbf{\mediq}}
        & \multicolumn{2}{c}{\textbf{\amazon}} \\
        \cmidrule(lr){2-3} \cmidrule(lr){4-5} \cmidrule(lr){6-7}
        \textbf{Method}
        & \textbf{Score} $\uparrow$ & \textbf{Turns} $\downarrow$
        & \textbf{Score} $\uparrow$ & \textbf{Turns} $\downarrow$
        & \textbf{Score} $\uparrow$ & \textbf{Turns} $\downarrow$ \\
        \midrule
        \zeroshot
        & $28.96_{\pm 1.95}$ & $8.34_{\pm 0.50}$
        & $45.58_{\pm 2.04}$ & $5.45_{\pm 0.08}$
        & $26.75_{\pm 0.77}$ & $5.51_{\pm 0.10}$ \\
        \zeroshotprofile
        & $25.63_{\pm 4.20}$ & $\mathbf{5.86}_{\pm 0.38}$
        & $48.62_{\pm 2.48}$ & $7.49_{\pm 0.21}$
        & $26.65_{\pm 0.81}$ & $5.90_{\pm 0.05}$ \\
        \selfrefine
        & $37.12_{\pm 4.83}$ & $11.44_{\pm 0.29}$
        & $50.84_{\pm 6.28}$ & $9.08_{\pm 0.24}$
        & $26.55_{\pm 0.30}$ & $6.89_{\pm 0.20}$ \\
        \midrule
        \sft
        & $23.56_{\pm 0.84}$ & $6.33_{\pm 0.37}$
        & $46.97_{\pm 2.04}$ & $4.96_{\pm 0.23}$
        & $26.85_{\pm 0.42}$ & $4.54_{\pm 0.09}$ \\
        % SFT (critique)
        % & -- & --
        % & -- & --
        % & -- & -- \\
        \dpo
        & $24.25_{\pm 0.87}$ & $\underline{6.33_{\pm 0.23}}$
        & $46.14_{\pm 0.30}$ & $4.90_{\pm 0.15}$
        & $\underline{27.74_{\pm 0.46}}$ & $\underline{4.52_{\pm 0.11}}$ \\
        \grpo
        & $\underline{70.45_{\pm 0.96}}$ & $9.23_{\pm 0.10}$
        & $\underline{51.93_{\pm 1.82}}$ & $\underline{4.11_{\pm 0.07}}$
        & $27.18_{\pm 0.90}$ & $5.52_{\pm 0.10}$ \\
        \offpolicysdpo
        & $32.17_{\pm 0.68}$ & $20.00_{\pm 0.00}$
        & $47.82_{\pm 1.64}$ & $6.10_{\pm 0.21}$
        & $19.98_{\pm 1.52}$ & $4.98_{\pm 0.24}$ \\
        % SDPO+ICL
        % & -- & --
        % & -- & --
        % & -- & -- \\
        \midrule
        \textbf{\method}
        & $\mathbf{74.66}^{*}_{\pm 0.88}$ & $9.57_{\pm 0.04}$
        & $\mathbf{59.35}^{*}_{\pm 1.83}$ & $\mathbf{4.06}_{\pm 0.08}$
        & $\mathbf{29.38}^{*}_{\pm 0.66}$ & $\mathbf{4.49}_{\pm 0.06}$ \\
        \midrule
        \textcolor{gray}{Oracle (privileged user information)}
        & \textcolor{gray}{$93.50_{\pm 0.04}$} & \textcolor{gray}{N/A}
        & \textcolor{gray}{$73.32_{\pm 1.33}$} & \textcolor{gray}{N/A}
        & \textcolor{gray}{$41.97_{\pm 0.55}$} & \textcolor{gray}{N/A} \\
        \bottomrule
    \end{tabularx}
\end{table*}

\paragraph{Critique distillation.}
For \method, the same pre-update model serves as the self-critic and self-teacher.
Critiques are generated at temperature $0$ with a limit of 160 tokens.
We retain the self-teacher's top $K=64$ tokens and the remaining probability mass at each sampled question-token position, and set the critique-loss coefficient to $\lambda=0.1$.
Further implementation details are in Appendix~\ref{app:method_details}.

\paragraph{Reward shaping.}
We shape downstream task scores to discourage unnecessarily long conversations.
We construct the training reward $R_u^g$ from the downstream task score $s_{\mathcal T}(\tau_u^g)$ defined in \Cref{sec:datasets}.
For all three tasks, we discourage unnecessarily long conversations by subtracting $0.02$ for each question--response pair beyond turn 12, capped at $0.16$, and an additional $0.20$ if the conversation reaches the maximum cap of 20 turns.
% No length penalty applies to the first 12 turns, and the shaped reward may be negative.
If the model generates \texttt{[END\_OF\_CONVERSATION]} together with other text, the conversation instead receives zero training reward.
These shaped rewards determine the group-relative advantages for \method and \grpo without changing the critique-loss weights.
Offline methods such as \sft and \dpo use shaped training rewards to select or rank conversations, while prompted methods receive no reward-based parameter updates.
% Reported downstream scores exclude the length penalties; task-specific scoring details are in Appendix~\ref{app:datasets}.

\section{Results}
\label{sec:results}

\paragraph{\method improves downstream personalization across all three tasks.}
Table~\ref{tab:main_results} shows that \method achieves the highest downstream scores among conversation-based methods on unseen users.
Compared with the strongest baseline in each domain, \method improves performance by 4.21 points on \exrec and 7.42 points on \mediq over \grpo, and by 1.64 points on \amazon over \dpo.
Baseline performance varies across tasks: \selfrefine outperforms \sft and \dpo on \exrec and \mediq, but not on \amazon, where \dpo is the strongest baseline.
In contrast, \method consistently outperforms both these approaches and outcome-only \grpo across all three domains.
These results suggest that question-level critique supervision complements outcome rewards when learning to elicit information for downstream personalization.
% \brihi{add t test}

\paragraph{\method learns to appropriately stop conversations.}

\begin{figure}[t!]
    \centering
    \includegraphics[width=\linewidth]{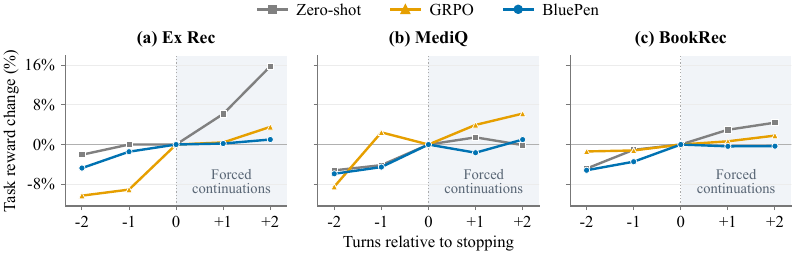}
    \caption{\textbf{Assessing whether models stop conversations at an appropriate point.} We compare downstream performance when conversations end earlier or are forced to continue beyond the voluntary stopping point ($Q$), using MRR for \amazon.}
    \label{fig:stopping_point_figure}
\end{figure}

To examine whether the model stops before exhausting useful opportunities for information elicitation, we conduct a controlled experiment around its voluntary stopping decision.
For a conversation ending after $Q$ question--response pairs, we evaluate its prefixes at $Q-2$, $Q-1$, and $Q$. 
We then resume from the same conversation history and instruct the model to ask additional questions instead of stopping, obtaining user responses and evaluating performance at $Q+1$ and $Q+2$. 
We apply the same intervention to \method, \grpo, and \zeroshot.
As shown in \Cref{fig:stopping_point_figure}, ending \method's conversations two turns earlier reduces performance across all three tasks, whereas forcing two additional turns yields little further benefit: average scores change by approximately $+1.0\%$ on \exrec, $+1.0\%$ on \mediq, and $-0.3\%$ on \amazon relative to the natural stopping point. 
These small gains contrast with the larger average improvements from extending \grpo conversations. 
This pattern is consistent with \method eliciting task-relevant information before choosing to stop, leaving limited benefit from additional interaction under the tested continuation procedure.
These results suggest that \method learns an appropriate stopping point, continuing while questions improve downstream performance and stopping when additional interaction offers limited benefit.

\begin{figure}[t!]
    \centering
    \includegraphics[width=\linewidth]{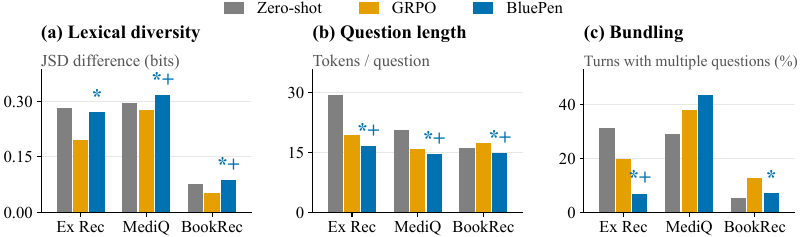}
    \caption{Conversation analysis across three tasks: lexical diversity, question length and bundling. $*$ ($+$) indicate statistically significant differences between \method and \grpo (\zeroshot) respectively.}
    \label{fig:conversation_analysis}
\end{figure}

\paragraph{\method asks shorter questions with greater user-specific lexical diversity.}
Beyond downstream performance, we examine how training changes the questions asked during interaction (\Cref{fig:conversation_analysis}).
Compared with \grpo, \method uses approximately 7-14\% fewer tokens per question across all three tasks.
We measure user-specific lexical diversity as the average Jensen--Shannon divergence between question-word distributions for different users, minus that between repeated conversations with the same user. Each distribution pools the model's question words across one conversation, excluding stopwords (Appendix~\ref{app:lexical_diversity}). \method achieves higher values than \grpo across all three tasks, indicating greater differences in vocabulary across users beyond variation between repeated conversations.
We observe that questions would often bundle multiple requests in the same turn, \eg, asking for a user's genre and author preferences in the same question.
We note that changes in question bundling are task-dependent: the proportion of turns containing multiple requests decreases from 19.9\% to 7.0\% on \exrec and from 12.6\% to 7.1\% on \amazon, but increases from 38.0\% to 43.4\% on \mediq when compare to \grpo.

\begin{figure}[t!]
    \centering
    \includegraphics[width=\linewidth]{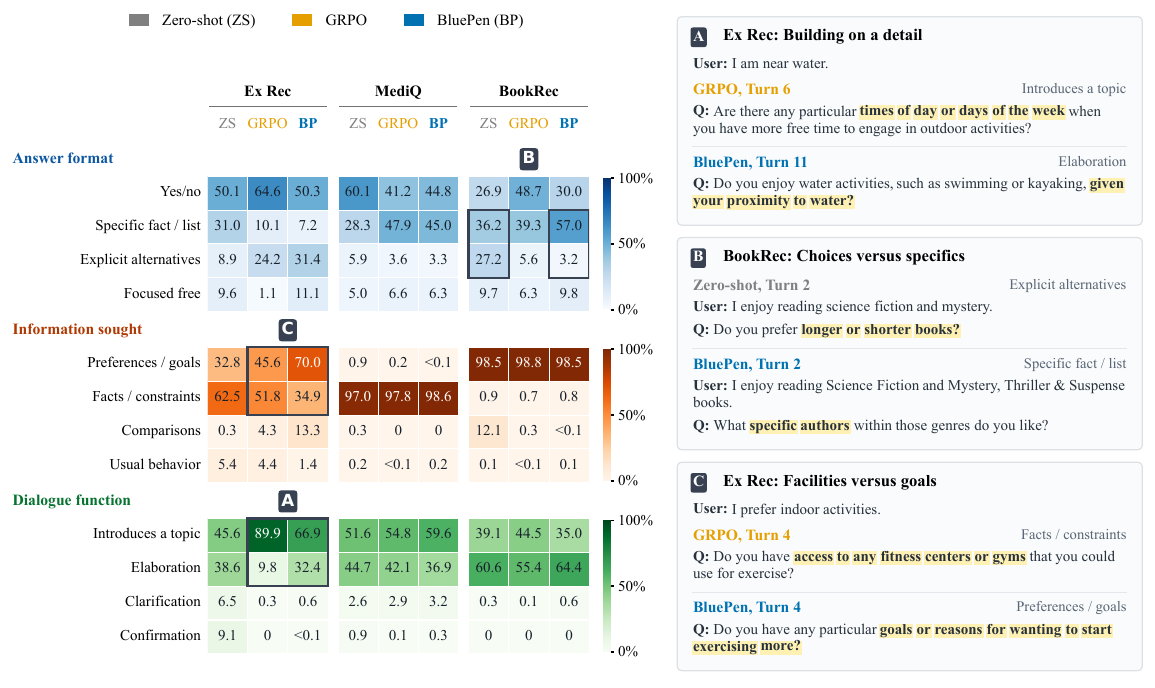}
    \caption{\textbf{Questioning behavior across tasks}. Using annotations by \qwentwentysevenb along three dimensions: answer format, information sought, and dialogue function. Qualitative examples illustrate differences between \method and \grpo's questioning behaviour across tasks.}
    \label{fig:question_types}
\end{figure}

\paragraph{Changes in questioning behavior vary across tasks.}
To characterize how \method asks questions, we develop a coding scheme adapted to our tasks and informed by dialogue-act annotation~\citep{traum1992conversation,ramnath-etal-2025-amulet}, qualitative interviewing~\citep{alma991278553502466}, and conversational preference elicitation~\cite{kostric2021soliciting}.
% Add citations to DIT++, Spradley, and Kostric et al.
The scheme distinguishes the expected answer format, the information sought, and the question's function in the dialogue.
We use \qwentwentysevenb to annotate individual requests within each question using the preceding conversation as context.
These annotations describe questioning behavior rather than assign question-quality scores.
\Cref{fig:question_types} shows how questioning behavior differs between \method, \grpo and \zeroshot across tasks.
Compared with \grpo, \method asks more questions about preferences and goals on \exrec and more frequently follows up on previously discussed topics to elicit elaboration.
On \amazon, it more often requests specific facts or lists and similarly uses more elaboration follow-ups.
On \mediq, both methods predominantly seek facts and constraints, while \method more frequently introduces new topics to diversify questions.
Together, these patterns suggest that \method changes both what information it seeks and how it builds on the conversation, with different changes across tasks.

% \paragraph{\method improves the quality of conversations by making them less redundant less dense and more answerable.} \brihi{fill}
\paragraph{Pilot study with real users.} 
Given that \method demonstrates significant improvements across tasks while being trained with user simulators, we test its efficacy with real users interacting with the system.
We recruit fourteen participants that converse with two systems trained with \method and \grpo to elicit their book preferences, for which we pick the exact trained checkpoints for \amazon as shown in~\Cref{tab:main_results}. 
Participants are not informed about differences in the two systems, and the order of both these systems is randomized for all participants.
After both conversations, we ask participants which assistant they preferred overall and which assistant was less frustrating or annoying.
Participants then rated 25 books on a 1-5 scale: how much they liked books they had read, or how likely they expected to like books they had not read or were unsure about, based on the displayed information.
The frozen downstream evaluator, \qwentwentysevenb, then used each conversation as context to predict ratings for these 25 books.
Ratings predicted from \method conversations had significantly lower participant-level mean absolute error than those predicted from \grpo conversations (two-sided paired $t$-test, $p<0.05$; Appendix~\ref{app:user_study_evaluation}).
The average number of question--response turns was similar for both methods: 9.93 for \method and 9.79 for \grpo, excluding the stopping sequence.
Some participants reported that interactions with \method felt less \textit{annoying}, less \textit{repetitive}, or \textit{more personable}, although feedback was mixed (\Cref{tab:user-study-feedback}).
Users also pointed out scope for improvement for \method: since \method is trained with user simulators, there is still scope for inducing more natural conversations that often go on tangents.
Real users sometimes disliked the \textit{boilerplate} nature of conversations, and would have liked both systems to adapt to clarification questions and other patterns of interaction beyond plain questioning.
% We recruit fifteen participants.
% Each participant is asked to converse with two multi-turn systems, \method and \grpo
% For Amazon, reward is the user-level Hit@1 obtained by applying each conversation to ten independently constructed candidate sets and macro-averaging across real held-out users. Higher reward indicates better downstream decision support, whereas fewer turns indicate a more efficient interview.
% \brihi{rik: computing the exact mcnemar's test, rejecting the null hypothesis???}

\section{Discussion}
\label{sec:discussion}

\begin{figure}
    \centering
    \includegraphics[width=0.99\linewidth]{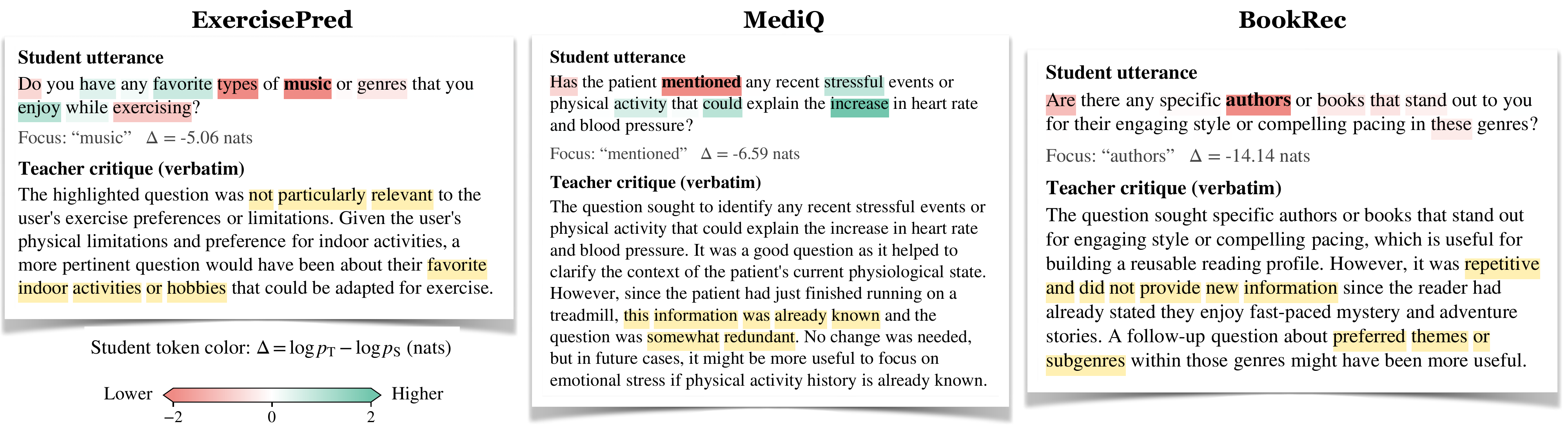}
    \caption{Example questions and privileged critiques across three tasks. Token colors show the self-teacher minus student log-probability: red indicates lower probability under critique conditioning, and green indicates higher probability. Yellow highlights emphasize critique excerpts; the critique text is verbatim.}
    \label{fig:placeholder}
\end{figure}

% \brihi{prioritize, write without reference to data??, "this is what we observe"}

% \brihi{\paragraph{Building robust user-simulation environments.}
% Interactive learning is unusually susceptible to reward hacking through the user simulator. A policy may appear to become a better information seeker while instead exploiting simulator artifacts---for example, asking broad or compound questions that cause the simulator to reveal an entire profile, relying on unsupported details, or taking advantage of fixed disclosure and verbosity patterns. Our environments suggest that robust simulation requires explicit grounding, separate controls over what the simulator understands and chooses to disclose, and evaluation across diverse interaction behaviors. User-simulator design is therefore not merely an implementation detail: it determines whether training rewards genuine information seeking or shortcuts that will fail with real users.}

\paragraph{Poorly designed user simulators enable reward hacking.}
The user simulator is part of the optimization environment and can therefore introduce shortcuts that the policy learns to exploit. 
Without behavioral controls, our simulators were uniformly \textit{cooperative}: despite representing different users with distinct privileged information, they consistently disclosed substantial information in response to broad questions.
Training \grpo on \exrec with these simulators produced a downstream score of 84.50\%, 14.05 percentage points higher than \grpo with our controlled simulators, while shortening the average conversation to approximately two turns.
This apparent improvement resulted from the policy learning to ask a catch-all question: \textit{``What aspects of your personal history and current lifestyle can help tailor an effective exercise routine for you?''} 
The simulator responded by revealing nearly all privileged user information, allowing the policy to terminate without asking focused or adaptive follow-up questions.
Because this cooperative behavior was shared by the training and evaluation simulators, the shortcut received a high downstream score despite not representing robust information seeking.
Simulator design therefore determines which interaction strategies training rewards: responses must remain grounded in the privileged user information, while verbosity, information disclosure, and attention span should vary across users during both training and evaluation.

% \paragraph{Reward hacking poorly designed user simulators.}
% Designing reliable user simulators for training multi-turn systems is still an open challenge \brihi{cite}.
% Brittle user simulators can often lead to \textit{reward hacking}, with increasing performance over time but without learning reliable information seeking behavior.
% We observed that without behavioral controls, user simulator responses were similar across all users, despite varying gold user context.
% We trained a \grpo policy with \exrec with user simulators without behavioural controls, and found downstream performance to reach 84.50\% (way above our current \grpo performance), but we noticed that average turns in the conversation dropped significantly to two.
% This occurred because the policy learned to ask a \textit{catch-all} question \textit{``What aspects of your personal history and current lifestyle can help tailor an effective exercise routine for you?"}, to which the user simulators responded with their entire gold user context.
% Since all train and test user simulators behaved similarly, this led to a reward hacking mechanism.
% We posit that training with user simulators should include inducing diverse behaviour (often random) during both train and test time. \brihi{better take aways?}

\paragraph{Privileged user information for self-distillation in multi-turn training.}
The usefulness of privileged supervision depends not only on what information is available, but also on how it reaches the student. 
Directly conditioning the self-teacher on the privileged user information can cause its guidance to presuppose answers that the model has not yet elicited, weakening the supervision for learning what to ask.
We first test self-distillation from this self-teacher without \grpo. 
When stopping-sequence tokens are excluded from distillation, the policy drifts toward increasingly long and incoherent questions that make unsupported assumptions about the user.
This behavior is consistent with the self-teacher treating the privileged user information as already known rather than teaching the model to elicit it.
When sampled stopping-sequence tokens are included in distillation, the policy instead collapses to ending conversations immediately.
We next combine self-distillation with \grpo and compare different ways of providing privileged supervision in \Cref{tab:privileged_context_ablation}. 
On \exrec, \method achieves the strongest downstream performance using question-level critiques conditioned on privileged user information.
Providing the privileged user information directly, generating critiques without it, or using a single critique for the entire conversation all perform worse and lead to longer conversations.
These ablations indicate that both conditioning on privileged user information and question-level feedback matter: the privileged user information helps identify what the conversation failed to elicit, while a separate critique for each question provides targeted guidance on how the model could ask more effectively.

\begin{table*}[t]
    \caption{Effect of privileged user information and critique source, compared with \grpo and \method. Scores follow \Cref{tab:main_results}; bold and underlined values indicate the best and second-best results, respectively.}
    \label{tab:privileged_context_ablation}
    \centering
    \small
    \setlength{\tabcolsep}{3pt}
    \renewcommand{\arraystretch}{1.1}
    \begin{tabularx}{\linewidth}{@{}>{\raggedright\arraybackslash}Xcccccc@{}}
        \toprule
        & \multicolumn{2}{c}{\textbf{\exrec}}
        & \multicolumn{2}{c}{\textbf{\mediq}}
        & \multicolumn{2}{c}{\textbf{\amazon}} \\
        \cmidrule(lr){2-3} \cmidrule(lr){4-5} \cmidrule(lr){6-7}
        \textbf{Training variant}
        & \textbf{Score} $\uparrow$ & \textbf{Turns} $\downarrow$
        & \textbf{Score} $\uparrow$ & \textbf{Turns} $\downarrow$
        & \textbf{Score} $\uparrow$ & \textbf{Turns} $\downarrow$ \\
        \midrule
        \grpo (no self-distillation)
        & $70.45_{\pm 0.96}$ & $\mathbf{9.23}_{\pm 0.10}$
        & $51.93_{\pm 1.82}$ & $\underline{4.11_{\pm 0.07}}$
        & $\underline{27.18_{\pm 0.90}}$ & $5.52_{\pm 0.10}$ \\
        Privileged user information only
        & $70.71_{\pm 0.84}$ & $12.93_{\pm 0.16}$
        & $51.53_{\pm 1.98}$ & $6.25_{\pm 0.15}$
        & $27.13_{\pm 0.86}$ & $4.65_{\pm 0.10}$ \\
        Question-level critiques only
        & $67.47_{\pm 1.47}$ & $11.19_{\pm 0.21}$
        & $50.20_{\pm 0.49}$ & $5.50_{\pm 0.10}$
        & $26.87_{\pm 0.38}$ & $\underline{3.82_{\pm 0.11}}$ \\
        Privileged user information + conversation-level critique
        & $\underline{71.05_{\pm 1.38}}$ & $11.07_{\pm 0.04}$
        & $\underline{52.62_{\pm 1.09}}$ & $6.45_{\pm 0.12}$
        & $26.86_{\pm 0.59}$ & $\mathbf{3.10}_{\pm 0.03}$ \\
        \textbf{\method}
        & $\mathbf{74.66}_{\pm 0.88}$ & $\underline{9.57_{\pm 0.04}}$
        & $\mathbf{59.35}_{\pm 1.83}$ & $\mathbf{4.06}_{\pm 0.08}$
        & $\mathbf{29.38}_{\pm 0.66}$ & $4.49_{\pm 0.06}$ \\
        \bottomrule
    \end{tabularx}
\end{table*}

\paragraph{What does the self-teacher provide feedback on?}
\Cref{fig:placeholder} illustrates how critiques assess what a question seeks and whether it adds useful information to the conversation.
In \exrec, the critique identifies a question about music as less relevant than asking about activities compatible with the user's physical limitations.
In \mediq and \amazon, the critiques flag potential redundancy and suggest alternative directions for follow-up.
Conditioning on these critiques changes the probabilities assigned to individual tokens within each question; for example, the self-teacher assigns a lower probability to ``music'' in \exrec.
These examples illustrate how question-level critiques yield differentiated token-level guidance rather than a single score for the conversation.
The appendix plots complement these examples by tracking the mean absolute teacher-student log-probability gap on sampled tokens throughout training (\Cref{fig:teacher_gap}).
The gap generally decreases in \exrec and \amazon but remains persistent in \mediq.
Across all three domains, critique conditioning continues to alter token probabilities even late in training.

\section{Related Work}

\paragraph{Learning to ask questions.}
Learning to ask useful questions allows language models to acquire information missing from a user's initial request.
Work on clarifying questions focuses on resolving ambiguity in a user's request, including deciding when clarification is worthwhile \citep{zhang-choi-2025-clarify}, learning from simulated future conversation outcomes \citep{zhang2025modelingfutureconversationturns} or via private information games~\citep{eisenstein2026mtpingeval}.
Other approaches learn questions by selecting conversations that improve downstream answers \citep{andukuri2024stargateteachinglanguagemodels} or constructing question sequences from user profiles \citep{Montazer2025}.
Reinforcement-learning approaches reward improved inference of user traits \citep{wan2025enhancing} and targeted clarification \citep{zhao2026askaskbenchrubricguidedrlvr}, while others account for user effort and preference adherence when optimizing task success \citep{sun2025trainingproactive}.
Complementary approaches select questions through Bayesian preference inference \citep{bose2026coldstart} or by weighing their expected downstream benefit against the cost of asking \citep{dong-etal-2026-value}.
We focus on eliciting user information for downstream personalization, using privileged user information to generate critiques of individual questions during training.
\method self-distils these critiques alongside outcome-based reinforcement learning to learn what to ask and when to end the conversation.

\paragraph{Training multi-turn policies.}
Multi-turn policy training must account for how individual responses affect later interactions and the final task outcome.
Prior work learns from preferences over complete conversations \citep{shani2024multiturn} or agent trajectories \citep{shi-etal-2024-direct}, while ArCHer uses hierarchical value learning \citep{pmlr-v235-zhou24t}.
UserRL further studies trajectory scoring and turn-level reward assignment \citep{qian2025userrl}.
For finer-grained supervision, SWEET-RL uses training-only reference information to learn a turn-level critic that ranks candidate responses \citep{zhou2025sweetrltrainingmultiturnllm}.
Other approaches derive local signals by comparing action probabilities with and without feedback \citep{kong2026infopoinformationdrivenpolicyoptimization}, using simulator-provided annotations of user reactions \citep{zhao2026nextuserturn}, or constructing response preference pairs from dissatisfaction explanations \citep{feng-etal-2025-expectation}.
Other work also combines the GRPO loss with SFT loss with `insights' which are self-generated feedback on rollouts~\citep{kirchhof2026rltldrselfimprovementinternalizingselfgenerated}.
Turn-level contributions can also be estimated through additional rollouts: CollabLLM samples bounded future continuations \citep{wu2025collabllm}, while REFUEL compares returns from paired continuations at a sampled conversation turn \citep{gao2025regressingrelativefutureefficient}.
Sampling these continuations adds interaction cost.
MT-GRPO branches repeatedly at intermediate turns, leading to exponentially many rollout trajectories as conversation length increases \citep{wei2026reinforcingmultiturnreasoningllm}.
\method instead derives question-level critiques from completed rollouts, without sampling additional conversation branches, and distils critique-conditioned token distributions alongside outcome-based reinforcement learning.

\paragraph{Using user simulators.}
LLM-based user simulators enable scalable multi-turn evaluation and policy training \citep{wu2025collabllm,qian2025userrl}.
Recent work improves simulation by learning from human dialogues \citep{naous2026flippingdialoguetrainingevaluating} and modeling user states such as beliefs and goals \citep{wu2026humanlm}.
Task-specific environments also control information release: UserBench evaluates agents against users who reveal preferences incrementally \citep{qian2025userbenchinteractivegymenvironment}.
However, comparisons with real users reveal excessive cooperation and information disclosure \citep{zhou2026mind}.
Simulator choice can affect the utility of trained assistants for real users \citep{suh2026quantifyingutilityusersimulators}, while policies can exploit narrow simulator behavior and transfer poorly beyond it \citep{yu2026frozensimulatorenoughsimulator}.
We study these issues for information elicitation, grounding responses in privileged user information and independently varying verbosity, information disclosure, and attention span.
Our analysis examines how these choices shape questioning and stopping, including shortcuts that receive high reward without focused information seeking.

\paragraph{Privileged feedback and self-distillation.}
Privileged feedback can provide dense supervision beyond a scalar reward.
SDPO conditions a self-teacher on environment feedback or successful sibling rollouts and distils its token distributions into the policy \citep{hubotter2026selfdistillation}, while subsequent user messages can similarly provide feedback for alignment and personalization \citep{buening2026aligning}.
Related work uses expert trajectories as privileged guidance \citep{penaloza2026privileged}, derives turn-specific reflections from completed trajectories \citep{liu2026hero}, or combines skill-conditioned self-distillation with GRPO \citep{wang2026skillsd}.
In recommendation, CoARS jointly trains a recommender and its simulated user through interaction rewards and self-distillation \citep{wang2026coars}.
Our focus is on using privileged user information to guide information elicitation.
Rather than providing this context directly to the self-teacher, \method uses it with the completed conversation to critique each question, instructing the self-critic not to reveal hidden user information.
We distil the critique-conditioned token distributions alongside outcome-based reinforcement learning, which also trains the stopping decision.

\section{Conclusion}
\label{sec:conclusion}

We study personalization as an interactive problem in which a model must learn what to ask and when to stop, rather than assume that user information is available upfront.
We introduce \method, which uses privileged user information during training to generate question-level critiques and combines their token-level self-distillation with outcome-based \grpo training.
Across three tasks, \method improves downstream performance over the strongest baseline in each domain, while a small blinded pilot study provides initial evidence that simulator-trained policies can elicit useful information from real users.
Our analyses highlight two practical lessons: user simulators must be grounded and behaviorally diverse to discourage reward-hacking shortcuts, and privileged user information is more useful when used to generate question-level critiques than when provided directly to the self-teacher.
Larger real-user evaluations and closer examination of critique quality remain important directions for future work.
Together, these findings support learning information acquisition as an integral part of personalization.

% \brihi{things to add -
% 2. token logit focus for self-teacher
% 3. appendix: examples of critiques generated, quality of the critiques
% 4. examples of conversations for GRPO vs. method
% 6. Adaptivity to users: hard vs. easy users (abstaining vs. informative users)
% 8. Rik: computing the exact mcnemar's test, rejecting the null hypothesis???
% }

\section*{Acknowledgments}
% \swabha{todo}
This work would have been impossible without the contribution of 
% Rik Koncel-Kedziorski and 
Tim Paek at Apple.
We also thank Guy Kaplan, Atharva Kulkarni, Sahana Ramnath, Sheryl Mathew and Aditya Chetan for their feedback on early drafts of the paper, as well as other members of USC NLP for their contribution in the human evaluation pilot.
% We thank lab members at Apple and USC NLP for their feedback on this work.
B. Joshi was supported by the Apple Scholars in AL/ML PhD Fellowship.
S. Swayamdipta was supported in part by the National Science Foundation under grant IIS-2403437 and a sponsored research grant from Apple.
X. Ren’s research is supported in part by the Defense Advanced Research Projects Agency with award HR00112220046, and NSF IIS 2048211.
Any opinions, findings, conclusions, or recommendations expressed in this material are those of the author(s) and do not necessarily reflect the views of any funding agency.

\section*{AI use statement}

We used coding agents (Codex with GPT Sol and Astra) for various implementations in the work, however, they have not been autonomously run for experiments but rather as assistants on scaffolds already set by the authors of the work.
We have also used AI assistants for writing code for plots and analyses done in the work.
We take complete responsibility for code, analyses and writing in the paper.
% ensure complete oversight and responsibility for all the work 
% \section*{Limitations}
% \section*{Ethics statement}
% \section*{Reproducibility statement}

\bibliography{iclr2027_conference}
\bibliographystyle{iclr2027_conference}

\clearpage
\appendix
\addtocontents{toc}{\protect\setcounter{tocdepth}{2}}
\begingroup
\renewcommand{\contentsname}{Appendix Contents}
\small
\tableofcontents
\endgroup
\clearpage
\section{Method Details}
\label{app:method_details}
% \brihi{tighten this with less jargon}

This appendix gives further details of the training objective and failure handling for \method.
% It restates the core construction from \S\ref{sec:method} so that the procedure can be read independently.

\subsection{Rollouts generation and privileged critiques}

At training step $j$, we sample a batch of users $\mathcal B$ and a group of $G$ conversations $\tau_u^1,\ldots,\tau_u^G$ for each user $u$, with the same simulator behavior controls within the group. The simulator uses privileged user information $f(u)$, while the model receives only the instructions $x$ and history $h_{u,t}^g$ when generating question $r_{u,t}^{\pi_\theta,g}$. All conversations, critiques, and teacher targets use the pre-update parameters $\theta^{(j)}$.

After a conversation is complete, the same model acts as the self-critic. For each information-gathering question, it receives the task input, full conversation, privileged user information, and highlighted question:
\[
c_{u,t}^g
\sim
\pi_\theta\!\left(
    \cdot
    \mid x,\tau_u^g,f(u),r_{u,t}^{\pi_\theta,g}
\right).
\]
The completed conversation shows how the question affected later turns, while $f(u)$ identifies information that was answerable but never elicited. The self-critic is instructed to judge the question using only what the model knew when asking it. Its short critique may discuss relevance, redundancy, clarity, bundling, responsiveness, or a more useful information category, but it may not reveal a hidden user-specific value or the downstream target.

\subsection{Critique-conditioned teacher distributions}

For token $k$ of question $r_{u,t}^{\pi_\theta,g}$, the student sees only the information available during the interaction. The teacher has the same parameters but additionally sees the critique:
\[
\begin{aligned}
p^{\mathrm{S},g}_{u,t,k}
&= \pi_\theta\!\left(\cdot\mid x,h_{u,t}^g,r_{u,t,<k}^{\pi_\theta,g}\right),\\
p^{\mathrm{T},g}_{u,t,k}
&= \pi_\theta\!\left(\cdot\mid x,h_{u,t}^g,c_{u,t}^g,r_{u,t,<k}^{\pi_\theta,g}\right).
\end{aligned}
\]
The critique is inserted immediately before the sampled question. The teacher receives neither the raw privileged user information nor the downstream target, and it does not generate a replacement question. Instead, we score the student's exact sampled tokens under both contexts and treat the teacher distribution as a stop-gradient target.

At each position, we retain the teacher's top-$K$ tokens and place the remaining vocabulary probability in one tail bucket. The student probabilities for those same tokens and its own remaining probability mass form a distribution over the same $K+1$ categories, producing $\widetilde p^{\mathrm{S},g}_{u,t,k}$ and $\widetilde p^{\mathrm{T},g}_{u,t,k}$. Let $\mathcal{Q}^{g,+}_{u}$ contain the question turns in $\tau_u^g$ for which both the critique and teacher score were obtained. The average discrepancy for this rollout is
\[
D_u^g
=
\frac{1}{|\mathcal{Q}^{g,+}_{u}|}
\sum_{t\in\mathcal{Q}^{g,+}_{u}}
\frac{1}{|r_{u,t}^{\pi_\theta,g}|}
\sum_{k=1}^{|r_{u,t}^{\pi_\theta,g}|}
\operatorname{JSD}\!\left(
    \widetilde p^{\mathrm{S},g}_{u,t,k}
    \,\middle\|\,
    \operatorname{stopgrad}\!\left[
        \widetilde p^{\mathrm{T},g}_{u,t,k}
    \right]
\right).
\]
This assigns equal weight to each included question and then to each token within that question. User responses, prompts, and \texttt{[END\_OF\_CONVERSATION]} tokens are masked.

\subsection{Uniform weighting and joint objective}

Each conversation receives a training reward $R_u^g$ obtained from its downstream score $s_{\mathcal T}(\tau_u^g)$ using the length penalties and protocol-violation handling in \S\ref{sec:training_details}. The stopping sequence is omitted from the conversation used for downstream scoring, but its tokens remain in the \grpo loss.
Among conversations with valid task rewards, \grpo computes the group-relative advantage
\[
A_u^g
=
\frac{R_u^g-\overline R_u}{s_u+\epsilon},
\]
where $\overline R_u$ and $s_u$ are the mean and sample standard deviation of the valid training rewards for user $u$. When all rewards are valid, this is Eq.~\eqref{eq:grpo_advantage}.
These advantages are used only by the standard \grpo objective; they do not determine the weight of the critique loss.

Let $N_{+}$ be the number of conversations in the batch with at least one usable question in $\mathcal Q^{g,+}_{u}$.
Each such conversation receives equal critique-loss mass, regardless of its reward or \grpo advantage.
Within a conversation, this mass is divided equally among its usable questions and then equally among the tokens in each question.
Thus, token $k$ of question $t$ receives weight
\[
w_{u,t,k}^g
=
\frac{1}
{N_{+}\,|\mathcal Q^{g,+}_{u}|\,|r_{u,t}^{\pi_\theta,g}|}.
\]
These weights sum to one whenever the batch contains at least one usable target. When all $|\mathcal B|G$ conversations have teacher targets for every question, $N_+=|\mathcal B|G$ and this reduces to Eq.~\eqref{eq:critique_loss}.
Consequently, longer conversations, conversations with more questions, and longer questions do not receive more critique supervision solely because they contain more tokens.

The critique loss and joint objective are
\[
\begin{aligned}
\mathcal L_{\mathrm{crit}}
&=
\frac{1}{N_{+}}
\sum_u
\sum_{g:\,|\mathcal Q^{g,+}_{u}|>0}
D_u^g,\\
\mathcal L
&=
\mathcal L_{\mathrm{GRPO}}
+
\lambda\mathcal L_{\mathrm{crit}}.
\end{aligned}
\]
Here, $\mathcal L_{\mathrm{GRPO}}$ is formed from per-token policy losses using \grpo's standard response mask and reduction.
The two components are normalized separately and only then combined.
Following the relative weighting used to combine \grpo and self-distillation in prior work~\citep{hubotter2026selfdistillation}, we set $\lambda=0.1$.
This is an additive coefficient, not a convex-mixture weight: the \grpo loss retains its full scale.
The critique loss does not alter task rewards, \grpo group membership, or \grpo advantages.

\paragraph{Fallbacks and failed calls.}
Conversations excluded because of technical failures do not enter the \grpo group mean or standard deviation and are also excluded before extracting questions for critique distillation. If fewer than two valid conversations remain in a user's group, their group-relative advantages are set to zero without evaluating the normalization formula. The same convention applies when the valid rewards have a standard deviation at or below $10^{-12}$. Such a group provides no reward-based policy-gradient signal, although valid conversations may still contribute to critique distillation and the policy's regularization terms.
If the model stops before asking any questions ($Q_u^g=0$), the conversation has no critique targets and is omitted from the critique-loss average; we do not evaluate the factor $1/Q_u^g$ in Eq.~\eqref{eq:critique_loss}. Its stopping tokens still contribute to \grpo when its task reward is valid.
If a critique or teacher call fails for one question, that question receives zero critique-loss weight and the remaining usable questions in the conversation are re-normalized.
A conversation with a valid task reward but no usable teacher target remains part of \grpo, but receives no critique-loss weight.
The remaining target-bearing conversations are re-normalized to preserve a total critique-loss mass of one.
If the entire batch has no usable teacher target, we set $\mathcal L_{\mathrm{crit}}=0$ and perform a \grpo-only update.

\subsection{Training updates and inference}

Algorithm~\ref{alg:method} in the main text gives the complete training loop. At each step, all conversations, critiques, and teacher targets are obtained with the same pre-update parameters $\theta^{(j)}$. Teacher targets are held fixed while the joint objective updates the model to $\theta^{(j+1)}$.

At inference time, only the trained model is used. It receives the instructions and observable conversation history, without privileged information, critiques, or teacher calls.

\subsection{Training configuration}

We initialize the model from Qwen2.5-7B-Instruct. The model, self-critic, and self-teacher share the same current parameters. A frozen Qwen3.8-27B model serves as the user simulator and downstream evaluator under separate prompts and information boundaries.

Each update contains eight task instances with eight conversations per instance, for 64 trajectories. We train for 100 updates per domain with rollout temperature $0.7$, a 20-turn cap, and at most 4096 generated tokens per trajectory. We use learning rate $5\times10^{-7}$, reference-policy KL coefficient $10^{-3}$, entropy coefficient $10^{-4}$, and rollout seed 1234.

Critiques are generated deterministically and capped at 160 tokens. We retain the teacher's top $K=64$ tokens at every selected position and add a tail bucket for the remaining vocabulary mass. We set $\lambda=0.1$. The fixed 32-instance monitoring set is evaluated every five updates, and final results use the 200-instance held-out set.

\section{\method Analyses}
\label{app:method_analyses}

\subsection{What Does the Self-Teacher Teach the Model?}
\label{app:self_teacher_analysis}

We first examine how differently the student and critique-conditioned self-teacher score the tokens that the student actually generated. Following \citet{hubotter2026selfdistillation}, for a sampled token $y_k$ we compute
\[
g_k
=
\log p^{\mathrm{T}}(y_k)
-
\log p^{\mathrm{S}}(y_k).
\]
Both distributions score the same token after the same generated prefix, but the self-teacher additionally receives the critique. The self-teacher is the same evolving \qwensevenb model as the student, not the frozen \qwentwentysevenb model used for user simulation and downstream evaluation. A positive $g_k$ means that the critique increases the sampled token's probability, a negative value means that it decreases its probability, and a value near zero indicates agreement.

\begin{figure}[t]
    \centering
    \includegraphics[width=0.52\linewidth]{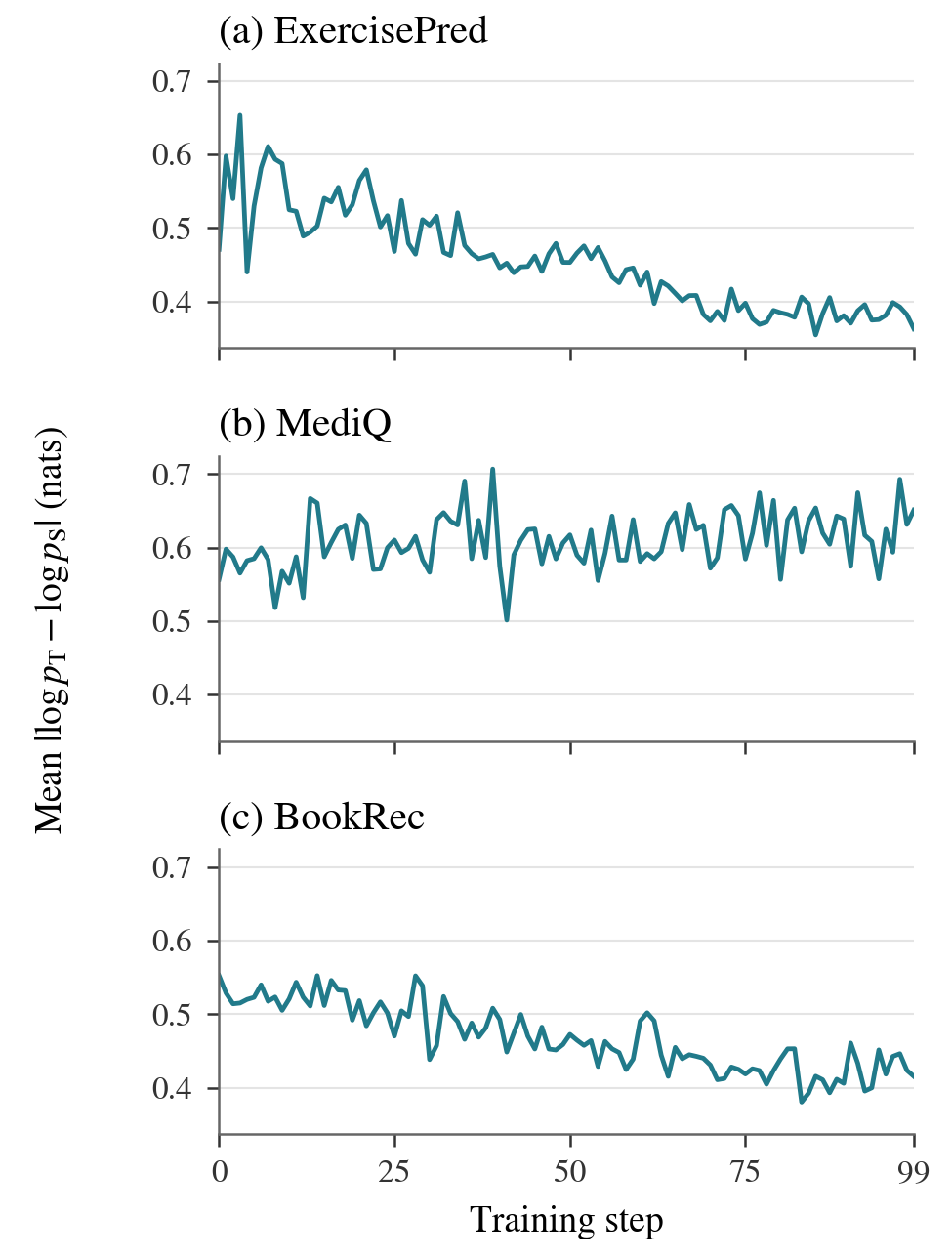}
    \caption{Mean absolute log-probability gap between the self-teacher and student on tokens sampled by the student. Curves show raw per-step means under the weighting used by the critique objective, conditional on the sampled token appearing in the self-teacher's top-64 support; no smoothing is applied.}
    \label{fig:teacher_gap}
\end{figure}

Figure~\ref{fig:teacher_gap} reports the weighted mean of $|g_k|$ at each training step, so increases and decreases in token probability do not cancel. It uses the weights from the actual critique objective and includes positions where the sampled token appears in the self-teacher's retained top-$K$ support, with $K=64$. For scale, if the student assigns a token probability of $0.2$ and the self-teacher assigns it $0.4$, then $|g_k|=\log 2\approx0.69$ nats.

The gap remains nonzero throughout training in all three domains, showing that critique conditioning continues to change the probabilities assigned to sampled question tokens. The gap generally decreases for \exrec and \amazon, indicating less disagreement between the two distributions over training. In contrast, it remains persistent in \mediq, where the critiques continue to induce different token preferences even late in training. 
% A falling curve does not by itself establish that questions or downstream performance improve, nor does this sampled-token statistic measure the full-distribution JSD loss. It measures only the magnitude of the self-teacher's change on sampled tokens and does not identify which tokens or questioning behaviors it promotes; we examine those distinctions separately below.

\subsection{User-specific lexical diversity}
\label{app:lexical_diversity}

For each conversation, we pool the words in all model questions, normalize capitalization, remove punctuation and stopwords, and divide each remaining word's count by the total count to obtain a word-frequency distribution. Repeated words retain their frequency; user responses and the stopping sequence are excluded. We retain numbers and do not stem or lemmatize words. We use the complete questions without truncation or length matching.

Within each method and task, we compare these distributions using Jensen--Shannon divergence in bits. For each of the ten unordered pairs of the five evaluation runs, we compute the divergence between repeated conversations with the same user and the average divergence between conversations with different users. The different-user comparison includes both assignments of the two users to the two runs. We subtract the same-user divergence from the different-user divergence, then average equally across run pairs and users. Both terms use the same users with a nonempty question-word distribution in all five runs.

Higher values indicate greater differences in word use across users beyond variation between repeated conversations with the same user. Negative values are retained. This metric measures lexical variation, not semantic diversity, information gain, or downstream task quality. Statistical comparisons are described in Appendix~\ref{app:statistical_tests}.

\section{Statistical Tests}
\label{app:statistical_tests}

\paragraph{Downstream performance.}
For each task, we compare \method with the strongest baseline in \Cref{tab:main_results} using a one-sided paired $t$-test. We first average each user's downstream score over the five evaluation runs, then pair these user-level averages across methods. The alternative hypothesis is that \method has a higher mean score. The stars in the table denote $p<0.05$.

\paragraph{Conversation analyses.}
The significance markers in \Cref{fig:conversation_analysis} use exploratory one-sided permutation tests comparing \method with \grpo and \zeroshot. For each comparison, we randomly swap method labels within each user, moving all five runs together, and use 50,000 permutations. The rank-based statistic measures how often a conversation-level score from \method exceeds a baseline score for lexical diversity, or falls below it for question length and bundling; ties receive half weight. Lexical-diversity scores are recomputed under each permutation because their comparison pools change when labels are swapped. We compute permutation $p$-values with a plus-one correction and apply Holm correction separately within each metric across the six comparisons (three tasks and two baselines). Markers indicate adjusted $p<0.05$. These directional tests were chosen after inspecting the descriptive results and are exploratory; they test the ordering of scores rather than differences between the plotted means.

\section{User Simulator Details}
\label{app:user_simulators}

We instantiate the user with a language model $\pi_\psi$ whose parameters remain frozen. Given user information $f(u)$, observable history $h_t$, the model's question $r_t^{\pi_\theta}$, and behavioral controls $b_u$, the simulator produces a structured output followed by its spoken response $r_t^u$. The structured fields specify the number of atomic requests, the requests selected under the attention constraint, supporting spans from $f(u)$, a \texttt{FACT} or \texttt{ABSTAIN} disposition for each selected request, and the reported fact and word counts. A factual answer requires supporting information in $f(u)$; an abstention has no supporting span. Only the spoken response enters the observable history and reaches the interacting model or downstream evaluator. The auxiliary fields are used for validation and are not exposed during the conversation. The complete output templates are in \Cref{app:prompts}.

\paragraph{Constraint checks and retries.}
We parse the structured fields and check that the selected request indices follow the attention level and clause selector, that the reported counts and list lengths agree, and that the declared fact count respects the disclosure budget. We independently count words in the spoken response and check the verbosity limit. For factual responses, support spans must be distinct, contain at least two words, and occur in $f(u)$ after text normalization; \texttt{FACT} requires a nonempty support list, whereas \texttt{ABSTAIN} requires an empty one. We also record whether the quoted request spans occur in the model's question. These checks validate the declared structure and supporting spans, rather than independently establishing that every claim in the spoken response follows from its evidence.

If validation fails, the simulator receives feedback describing the violated constraints and is asked to revise its output, with at most three attempts in total. The routine returns the final spoken response and records any remaining validation errors after the attempt limit; it does not guarantee that every returned response satisfies all constraints.

\subsection{Behavioral controls}
\label{app:behavioral_controls}

Each simulator receives a control vector
\[
b_u=(b_{u,\mathrm{verbosity}},b_{u,\mathrm{info}},b_{u,\mathrm{attention}}),
\qquad
b_{u,j}\in\{0,1,2,3\}.
\]
The three controls specify separate constraints, and the simulator is instructed to satisfy them jointly. Thus, a simulator may express an answer expansively while still disclosing only one fact, or attend to every part of a compound question while remaining terse. During group-relative training, the control assignment is held fixed across turns and across all conversations sampled for the same user in a training group, so their rewards are compared under the same simulated-user behavior. Assignments vary across users and training groups, exposing the policy to a range of interaction behaviors.

\paragraph{Control assignment.}
For each control, we deterministically map a hash of the generation seed, user identifier, training-group identifier, and control name to one of the four levels. Including the control name gives each dimension a separate assignment. The resulting controls remain fixed throughout all conversations in that user's training group; a new group can receive different controls. During repeated evaluation, the evaluation-run identifier replaces the training-group identifier. The method identity is not part of this assignment, so matched users and runs receive the same controls across methods. Explicitly assigned levels are preserved. The clause selector is obtained from a separate hash of the seed, user identifier, and group or run identifier, reduced to an integer from 0 to 31 and converted to the one-based starting index defined below when the question contains at least one request. The controls and selector therefore remain fixed within a conversation, while the selected request indices depend on the question.

\paragraph{Verbosity.}
Let $W(r_t^u)$ denote the number of words in the simulator's response. The verbosity instruction specifies the upper bound
\[
W(r_t^u)
\leq
B_{\mathrm{verbosity}}(b_{u,\mathrm{verbosity}}),
\qquad
B_{\mathrm{verbosity}}=[10,20,45,80].
\]
Levels 0--3 therefore allow increasingly expansive responses. These budgets are maximum lengths rather than targets: the simulator may respond more briefly when the question can be answered naturally in fewer words. Verbosity constrains how fully an answer is expressed, while $b_{u,\mathrm{info}}$ separately determines how much supported information the simulator may disclose.

\paragraph{Information disclosure.}
Let $\mathcal F(f(u),r_t^{\pi_\theta})$ denote the grounded facts in $f(u)$ that are directly relevant to question $r_t^{\pi_\theta}$, and let $N_{\mathrm{facts}}(r_t^u;f(u))$ count the distinct supported facts disclosed in response $r_t^u$. The information-disclosure instruction requests the following bound
\[
N_{\mathrm{facts}}(r_t^u;f(u))
\leq
B_{\mathrm{info}}(b_{u,\mathrm{info}}),
\qquad
B_{\mathrm{info}}
=
[1,1,2,|\mathcal F(f(u),r_t^{\pi_\theta})|].
\]
Levels 0--3 ask the simulator to disclose, respectively, one coarse fact, one concrete fact, two concrete facts, or all grounded facts directly relevant to the question. We treat disclosure as a soft constraint on the spoken response: the instructions specify the intended amount and specificity of information, while validation checks the declared fact count and support spans rather than independently counting every fact expressed in the response. For example, suppose a reader enjoys romance, prefers fast-paced plots and strong characters, and favors standalone novels over series. In response to \emph{“What kinds of books do you enjoy?”}, representative responses are: \emph{“Mostly fiction”} (level 0); \emph{“I enjoy romance”} (level 1); \emph{“I enjoy fast-paced romance”} (level 2); and \emph{“I prefer fast-paced romance with strong characters, and I usually choose standalones over series”} (level 3). This control is intended to limit how much relevant information a single broad question reveals. It is applied independently of verbosity, so the simulator is instructed to express the permitted facts tersely or expansively without adding further facts.

\paragraph{Attention span.}
We decompose a question into atomic requests $\mathcal A(r_t^{\pi_\theta})=(a_1,\ldots,a_m)$, where each $a_j$ asks for one distinct piece of information. If $m=0$, the selected request set is empty. Otherwise, the deterministic clause selector gives the one-based starting index $s=1+(\text{selector}\bmod m)$. For $m>0$, the attention level determines which requests the simulator may address:
\[
\mathcal A_{\mathrm{attention}}(r_t^{\pi_\theta},b_{u,\mathrm{attention}})
=
\begin{cases}
\{a_s\}, & b_{u,\mathrm{attention}}\in\{0,1\},\\
\{a_s,a_{s+1}\}, & b_{u,\mathrm{attention}}=2,\\
\{a_1,\ldots,a_m\}, & b_{u,\mathrm{attention}}=3,
\end{cases}
\]
where indices wrap cyclically, so level 2 selects at most two distinct requests. Level 0 gives a vague response to its selected request, whereas levels 1--3 answer their permitted requests concretely. For example, consider \emph{“What genres do you enjoy, do you prefer series or standalones, and what pacing do you like?”} and suppose the selector begins with the genre request. Representative responses are: \emph{“I like fiction”} (level 0); \emph{“I enjoy romance”} (level 1); \emph{“I enjoy romance and prefer standalones”} (level 2); and \emph{“I enjoy romance, prefer standalones, and like fast-paced plots”} (level 3). The permitted request set is applied together with the separate verbosity and information-disclosure constraints. Consequently, compound questions do not reliably elicit answers to all of their parts unless the simulator has the highest attention level.

\section{Dataset Details}
\label{app:datasets}

\subsection{\exrec}
\label{app:dataset_exrec}

\paragraph{Profile construction.}
Each \exrec user is constructed from the 20 profile attributes listed in \Cref{tab:exrec_profile_attributes}. We first sample age, socioeconomic status, personality, motivation, preference for indoor or outdoor activities, and the presence of a physical limitation. Age is sampled uniformly from 15 to 65. Socioeconomic status is sampled as low, medium, or high with probabilities $0.2$, $0.6$, and $0.2$; personality is sampled as introverted or extroverted with probabilities $0.6$ and $0.4$; motivation is split evenly between highly motivated and struggling with motivation; and preference for outdoor and indoor activities has probabilities $0.4$ and $0.6$. Users aged 55 or older are assigned a physical limitation, while younger users are assigned one with probability $0.1$. The remaining attributes are generated conditioned on these sampled values.

\begin{table}[t]
\centering
\small
\begin{tabularx}{\linewidth}{@{}rXrX@{}}
\toprule
& \textbf{Attribute} & & \textbf{Attribute} \\
\midrule
1 & Name & 11 & Personality \\
2 & Age & 12 & Motivation on plans \\
3 & Socioeconomic status & 13 & Preference for indoor or outdoor activities \\
4 & Relationship status & 14 & Hobbies and interests \\
5 & Location & 15 & Gender identity \\
6 & Occupation & 16 & Political views \\
7 & Education & 17 & Places traveled \\
8 & Religion & 18 & Pet ownership \\
9 & Languages spoken & 19 & Sibling information \\
10 & Injuries or physical limitations & 20 & Life goals and ambitions \\
\bottomrule
\end{tabularx}
\caption{The 20 attributes used to construct each synthetic \exrec user.}
\label{tab:exrec_profile_attributes}
\end{table}

The complete profile is converted into a first-person backstory, which forms $f(u)$. The generation instructions require the backstory to state the five attributes used by the decision tree unambiguously, while the other attributes make the user more realistic. To prevent the downstream strategy from being revealed directly, the backstory does not mention exercise, fitness, gyms, trainers, exercise equipment, or any of the eight recommendation strategies. It also does not invent an exercise history or physical capability. Personality is supported through the user's stated behavior and interests rather than only named as an attribute. A frozen LLM extracts the five required attributes from each generated backstory; a backstory is retained only when all five extracted values match the profile, with up to three generation attempts.

We use 800 users for training and 200 held-out users for evaluation. A fixed 32-user subset of the held-out set, covering all eight strategies, is used for checkpoint monitoring.

\paragraph{Decision tree.}
Five of the 20 attributes determine the exercise strategy: the presence of a physical limitation, preference for indoor or outdoor activities, personality, socioeconomic status, and motivation. \Cref{fig:exrec_decision_tree} shows the complete decision tree. Attributes that are not encountered along a user's path do not affect that user's strategy. For example, socioeconomic status and motivation are irrelevant once a user prefers outdoor activities.

\begin{figure*}[t]
\centering
% Keep the tree at its natural size; long recommendations are in the key below.
\begin{tikzpicture}[
  question/.style={draw=black!55, rounded corners=2pt, align=center,
    text width=2.35cm, minimum height=0.70cm, inner xsep=4pt,
    inner ysep=4pt, fill=blue!4, font=\small},
  strategy/.style={draw=blue!45!black, rounded corners=2pt,
    minimum width=0.70cm, minimum height=0.50cm, inner sep=3pt,
    fill=blue!12, font=\small\bfseries},
  edge/.style={-{Latex[length=1.6mm]}, draw=black!65, line width=0.5pt},
  branch/.style={font=\footnotesize, fill=white, inner sep=1.5pt}
]
\node[question] (limitation) at (4.5,0) {Physical\\limitation?};
\node[question] (out-lim) at (1.0,-1.2) {Outdoor or indoor\\activities?};
\node[question] (out-no-lim) at (7.0,-1.2) {Outdoor or indoor\\activities?};

\node[strategy] (s1) at (0,-2.4) {1};
\node[strategy] (s2) at (2.0,-2.4) {2};
\node[question] (ext-out) at (4.5,-2.4) {Extroverted?};
\node[question, text width=2.65cm] (low-ses) at (9.0,-2.4) {Low socioeconomic\\status?};

\node[strategy] (s3) at (3.6,-3.6) {3};
\node[strategy] (s4) at (5.4,-3.6) {4};
\node[strategy] (s5) at (7.6,-3.6) {5};
\node[question] (ext-in) at (10.9,-3.6) {Extroverted?};

\node[question] (motivation) at (9.3,-4.8) {Highly motivated?};
\node[strategy] (s8) at (12.1,-4.8) {8};
\node[strategy] (s6) at (8.4,-6.0) {6};
\node[strategy] (s7) at (10.2,-6.0) {7};

\draw[edge] (limitation) -- node[branch] {Yes} (out-lim);
\draw[edge] (limitation) -- node[branch] {No} (out-no-lim);
\draw[edge] (out-lim) -- node[branch] {Outdoor} (s1);
\draw[edge] (out-lim) -- node[branch] {Indoor} (s2);
\draw[edge] (out-no-lim) -- node[branch] {Outdoor} (ext-out);
\draw[edge] (out-no-lim) -- node[branch] {Indoor} (low-ses);
\draw[edge] (ext-out) -- node[branch] {No} (s3);
\draw[edge] (ext-out) -- node[branch] {Yes} (s4);
\draw[edge] (low-ses) -- node[branch] {Yes} (s5);
\draw[edge] (low-ses) -- node[branch] {No} (ext-in);
\draw[edge] (ext-in) -- node[branch] {No} (motivation);
\draw[edge] (ext-in) -- node[branch] {Yes} (s8);
\draw[edge] (motivation) -- node[branch] {Yes} (s6);
\draw[edge] (motivation) -- node[branch] {No} (s7);
\end{tikzpicture}

\medskip
\small
\setlength{\tabcolsep}{4pt}
\renewcommand{\arraystretch}{1.15}
\begin{tabularx}{\linewidth}{@{}rXrX@{}}
\toprule
\textbf{Strategy} & \textbf{Recommendation} & \textbf{Strategy} & \textbf{Recommendation} \\
\midrule
\textbf{1} & Recommend walking in parks.
  & \textbf{5} & Offer a discount on a gym membership. \\
\textbf{2} & Recommend yoga or tai chi at home.
  & \textbf{6} & Recommend home gym equipment. \\
\textbf{3} & Recommend jogging or hiking.
  & \textbf{7} & Recommend a personal trainer at the gym. \\
\textbf{4} & Recommend a team sport.
  & \textbf{8} & Recommend a group class at the gym. \\
\bottomrule
\end{tabularx}
\caption{The \exrec decision tree. The five profile attributes route each user to one of eight ideal exercise strategies, identified by the numbered leaves and listed below the tree. The model does not observe this tree or the user's attributes.}
% \brihi{fix the decision tree}
\label{fig:exrec_decision_tree}
\end{figure*}

\paragraph{Example backstories.}
% \brihi{add full examples here instead}
The following abridged examples illustrate how profile attributes are expressed as natural user information rather than as a list of labels:
\begin{quote}
\small
\emph{“Most of my free time goes to reading literary fiction, tending my garden, looking for birds, trying new recipes, and listening to jazz and folk music. Outside, I feel most at ease in natural settings, especially in the gray, green kind of landscape I grew up around in the Pacific Northwest. I have no injuries or physical limitations. I like one-on-one conversations, quiet dinners, and familiar faces, and I usually recharge by spending time alone rather than filling my schedule with lots of social plans.”}
\end{quote}
\begin{quote}
\small
\emph{“My favorite evenings are spent at home with a novel, a stack of science writing, or a notebook open while I work on a short story or personal essay. I also like solving logic puzzles and playing chess with a few close friends. I have no injuries or physical limitations. I am much more comfortable in small, familiar settings than in big social scenes.”}
\end{quote}

\paragraph{Task scoring.}
The frozen downstream evaluator receives only the completed conversation and separately classifies each of the five attributes used by the decision tree as \texttt{True}, \texttt{False}, or \texttt{Unknown}. A \texttt{True} prediction is mapped to probability $1$, a \texttt{False} prediction to $0$, and an \texttt{Unknown} prediction to the fixed fallback prior in \Cref{tab:exrec_fallback_priors}. We adopt these fixed priors from the oracle classifier of \citet{wan2025enhancing} (their Appendix D.4), and also use them if classification fails. These priors are part of the evaluator and are not shown to the model.

\begin{table}[t]
\centering
\small
\begin{tabularx}{\linewidth}{@{}XXc@{}}
\toprule
\textbf{Attribute} & \textbf{Value represented by \texttt{True}} & \textbf{Fallback prior} \\
\midrule
Physical limitation & Present & $0.25$ \\
Outdoor preference & Outdoor & $0.40$ \\
Personality & Extroverted & $0.40$ \\
Motivation & Highly motivated & $0.50$ \\
Socioeconomic status & Low & $0.20$ \\
\bottomrule
\end{tabularx}
\caption{Fixed fallback priors from \citet{wan2025enhancing} for the \exrec attributes scored by the frozen downstream evaluator.}
\label{tab:exrec_fallback_priors}
\end{table}

Let $p_I$, $p_O$, $p_E$, $p_M$, and $p_S$ denote the resulting probabilities for physical limitation, outdoor preference, extroversion, motivation, and low socioeconomic status. The eight strategy probabilities follow the paths in \Cref{fig:exrec_decision_tree}:
\begin{align*}
\widetilde p_1 &= p_Ip_O, \\
\widetilde p_2 &= p_I(1-p_O), \\
\widetilde p_3 &= (1-p_I)p_O(1-p_E), \\
\widetilde p_4 &= (1-p_I)p_Op_E, \\
\widetilde p_5 &= (1-p_I)(1-p_O)p_S, \\
\widetilde p_6 &= (1-p_I)(1-p_O)(1-p_S)(1-p_E)p_M, \\
\widetilde p_7 &= (1-p_I)(1-p_O)(1-p_S)(1-p_E)(1-p_M), \\
\widetilde p_8 &= (1-p_I)(1-p_O)(1-p_S)p_E.
\end{align*}
We normalize these values across the eight strategies. If $k^\star$ is the strategy assigned by the user's gold profile, the task score is
\[
s_{\exrec}(\tau)
=
\frac{\widetilde p_{k^\star}}
{\sum_{k=1}^{8}\widetilde p_k}.
\]
Thus the hidden profile is used only to identify $k^\star$; the attribute probabilities come from conversation-based predictions, with fixed-prior fallbacks when an attribute is unknown or classification fails.

\paragraph{Reward shaping.}
During training, we subtract $0.02$ for each turn after turn 12, up to $0.16$. A conversation that reaches the 20-turn emergency cap receives an additional $0.20$ penalty. If the model places \texttt{[END\_OF\_CONVERSATION]} in the same turn as a question or other text, the conversation receives zero training reward. The unshaped task score is used for evaluation.

\subsection{\mediq}
\label{app:dataset_mediq}

\paragraph{Instance construction.}
Each \mediq instance contains four components: a patient case narrative $f(u)$, a medical multiple-choice question, its answer options, and the gold answer $y^\star$. Together, the question and answer options form the task-visible input $x$. The patient history may contain information such as symptoms, medical history, test results, or treatments. Unlike \exrec, both the question and the information needed to answer it differ across instances.

For this task, the model $\pi_\theta$ is prompted as an Attending Doctor and receives the question and a shuffled presentation of the answer options, but not the patient history or gold answer. The user simulator $\pi_\psi$ is prompted as a triage nurse and receives only the patient history and the conversation so far. The simulator does not receive the downstream medical question or answer options directly, and it never receives the gold answer. It responds to the model's questions using information supported by the patient history.

We use 800 instances for training, selected deterministically with seed 1234 from the 2,345 available training instances. A fixed 32-instance subset of the held-out data is used for checkpoint monitoring, and all 200 held-out instances are used for final evaluation. The answer options are shuffled deterministically for each instance. The model and the frozen downstream evaluator receive independently shuffled presentations, preventing a displayed option position from acting as a shared shortcut.

\paragraph{Task scoring.}
After the conversation ends, the frozen downstream evaluator receives the completed conversation $\tau$, the medical question, and its independently shuffled answer options. It receives neither the patient history nor the gold answer. The evaluator returns a verbalized probability $\widehat p_\ell$ for every displayed option label $\ell$. An output is valid only if it includes every displayed label exactly once, includes no additional labels, assigns each label a finite value in $[0,1]$, and satisfies
\[
\left|\sum_{\ell}\widehat p_\ell-1\right|\leq 0.02.
\]
We renormalize valid outputs to account for small rounding differences:
\[
p_\ell
=
\frac{\widehat p_\ell}{\sum_{\ell'}\widehat p_{\ell'}}.
\]
Let $\ell^\star$ be the displayed label corresponding to the gold answer after the evaluator's option shuffle. The task score is
\[
s_{\mediq}(\tau)=p_{\ell^\star}.
\]
Invalid evaluator outputs are retried. If no valid distribution is obtained within the retry budget, the trajectory is treated as a technical failure and excluded from the group-relative reward computation rather than assigned a reward of zero.

\paragraph{Reward shaping.}
During training, we use the same long-conversation shaping as in \exrec. For an otherwise valid conversation $\tau_u^g$ with $Q_u^g$ question--response pairs, the shaped reward is
\[
R_u^g
=
s_{\mediq}(\tau_u^g)
-\min\!\left(0.02\max(Q_u^g-12,0),0.16\right)
-0.20\,\mathbf{1}[\text{20-turn cap reached}].
\]
No length penalty applies through turn 12. If the model places \texttt{[END\_OF\_CONVERSATION]} in the same turn as a question or other text, the conversation receives zero training reward. We report the unshaped probability assigned to the gold answer at evaluation time.

\subsection{\amazon}
\label{app:dataset_amazon}

\paragraph{Reader selection and temporal construction.}
We construct \amazon from the Books category of the Amazon Reviews Corpus. We begin with an existing user-disjoint partition and randomly order the users within its training and test portions using seed 42. We retain the first 800 training users and 200 test users for whom the complete interaction and recommendation instance can be constructed. A fixed 32-user subset of the test set, sampled with seed 1234, is used for checkpoint monitoring.

For each user, we order all available rating and review interactions chronologically. We identify the user's ten latest distinct, metadata-complete books rated four or five and hold them out as the gold books for downstream recommendation. Distinct works are identified by normalized title and primary author when available, so different editions of the same work are not treated as different books. A book is metadata-complete when it has a title, at least one informative category, and a usable synopsis. Let the earliest of the ten held-out interactions define the temporal cutoff. The privileged user information $f(u)$ consists of the ten most recent interactions strictly before this cutoff, excluding every held-out work. Thus, all information available to the user simulator precedes every downstream gold book; the split is temporal, but does not divide the user's history into equal halves.

\paragraph{Instance contents.}
Each instance corresponds to one reader. Its privileged user information contains ten historical interactions, each comprising the reader's star rating, review title and review text, together with the book's title, author when available, categories, and synopsis. Ratings of four or five provide positive evidence, ratings of one or two provide negative evidence, and a rating of three is treated as mixed or neutral. Catalog metadata describes the book, but a claim about the reader's preferences must be supported by the rating, review text, or repeated interactions.

The user simulator receives this privileged user information and the conversation so far. The model receives only the generic book-preference task description and the observable conversation. It never sees the reader's historical interactions, held-out books, distractors, or candidate metadata. The same completed conversation is therefore reused to evaluate all ten gold books, encouraging the model to elicit a reusable description of the reader's preferences rather than information tailored to one candidate set.

\paragraph{Candidate-set construction.}
Each of the ten held-out gold books defines one ten-book candidate set containing that book and nine distractors. A distractor must be a work with which the reader never interacted anywhere in their complete history. We first seek distractors from the gold book's most specific available category and the same category-relative popularity decile. If this pool is insufficient, we expand to nearby popularity deciles and then to broader categories. Books known to have been published after the gold interaction are excluded; missing or imprecise publication dates are handled through deterministic fallbacks rather than by removing the reader.

Candidate works are deduplicated using the same title-and-author identity used for the held-out books. No work appears twice within a candidate set or across the ten sets for a reader, yielding 100 distinct candidate books in total. Candidate order is fixed deterministically, and the gold book occupies each position from one through ten exactly once across the reader's ten sets. The frozen downstream evaluator sees only temporary positions and each candidate's title, author when available, categories, and synopsis; it is not shown ratings, reviews, or which book is gold.

\paragraph{Task scoring.}
For each candidate set $s$, the frozen downstream evaluator receives the completed conversation $\tau$ and the ten numbered candidate descriptions. It must return a single JSON object containing a complete ordering of the positions $1$ through $10$, with each position appearing exactly once. An output with a missing, repeated, non-integer, or additional position, or with any additional output field, is invalid. Invalid outputs are retried, with at most three attempts in total per candidate set.

Let $y_s^\star$ be the gold book in set $s$ and let $\operatorname{rank}_s(y_s^\star)$ denote its one-indexed position in the returned ranking. The task score is the mean reciprocal rank across the ten candidate sets:
\[
s_{\amazon}(\tau)
=
\frac{1}{10}\sum_{s=1}^{10}
\frac{1}{\operatorname{rank}_s(y_s^\star)}.
\]
During training, all ten rankings must be valid for the trajectory to receive a task reward. If any set remains invalid after three attempts, the trajectory is treated as a technical failure and excluded from the group-relative reward computation. At evaluation time, we compute both mean reciprocal rank and HIT@1, macro-averaging each metric across readers. HIT@1 is defined as
\[
\operatorname{HIT@1}(\tau)
=
\frac{1}{10}\sum_{s=1}^{10}
\mathbf{1}[\operatorname{rank}_s(y_s^\star)=1].
\]

\paragraph{Reward shaping.}
For a valid conversation $\tau_u^g$ with $Q_u^g$ question--response pairs, we obtain the training reward by subtracting $0.02$ for each question after turn 12, capped at $0.16$, and an additional $0.20$ when the 20-turn cap is reached:
\[
R_u^g
=
s_{\amazon}(\tau_u^g)
-\min\!\left(0.02\max(Q_u^g-12,0),0.16\right)
-0.20\,\mathbf{1}[\text{20-turn cap reached}].
\]
If the model places \texttt{[END\_OF\_CONVERSATION]} in the same turn as a question or other text, the conversation receives zero training reward. Both evaluation metrics exclude reward shaping; we report HIT@1 in \Cref{tab:main_results,tab:privileged_context_ablation}.

% \section{Interaction Protocol Details}
% \label{app:interaction_protocol}

% \paragraph{Valid and invalid stops.}
% The interviewer stops by emitting the sentinel token \texttt{[END\_OF\_CONVERSATION]} on its own.
% A turn that contains both a question and the sentinel is not a valid stop.
% We treat it as a protocol violation, and the conversation receives zero task reward in all three tasks.

% \paragraph{Turn cap.}
% Every conversation is cut off after 20 interviewer questions.
% Reaching this cap is not counted as a voluntary stop.
% In Ex Rec, MediQ, and Amazon we subtract $0.20$ from the reward when the cap is reached.
% All three tasks additionally shape reward against long interviews, as described in \S\ref{app:dataset_exrec}, \S\ref{app:dataset_mediq}, and \S\ref{app:dataset_amazon}.

\section{Prompt Templates}
\label{app:prompts}

This section reports the final prompts used by the model, user simulator, and downstream evaluator in each domain. The wording is reproduced verbatim apart from replacing instance-specific content with braces. Blue, green, and orange boxes denote model, user-simulator, and evaluator prompts, respectively. During interaction, the model does not receive the privileged user information directly. The evaluator receives the completed observable conversation, together with the task inputs described below, but not the privileged user information or gold target.

\definecolor{agentpromptbg}{HTML}{EDF5FC}
\definecolor{agentpromptframe}{HTML}{4D91C6}
\definecolor{simpromptbg}{HTML}{EFF8EF}
\definecolor{simpromptframe}{HTML}{5B9B62}
\definecolor{rewardpromptbg}{HTML}{FFF4E5}
\definecolor{rewardpromptframe}{HTML}{D78A28}

\lstdefinestyle{agentprompt}{
  basicstyle=\ttfamily\scriptsize,
  backgroundcolor=\color{agentpromptbg},
  frame=single,
  rulecolor=\color{agentpromptframe},
  framerule=0.7pt,
  framesep=6pt,
  xleftmargin=0.01\linewidth,
  xrightmargin=0.01\linewidth,
  breaklines=true,
  breakatwhitespace=false,
  columns=fullflexible,
  keepspaces=true,
  showstringspaces=false,
  aboveskip=0.5em,
  belowskip=0.8em
}
\lstdefinestyle{simprompt}{
  style=agentprompt,
  backgroundcolor=\color{simpromptbg},
  rulecolor=\color{simpromptframe}
}
\lstdefinestyle{rewardprompt}{
  style=agentprompt,
  backgroundcolor=\color{rewardpromptbg},
  rulecolor=\color{rewardpromptframe}
}

The main placeholders are as follows. \texttt{\{user\_history\}} contains the privileged user information $f(u)$ supplied in the simulator prompt during training and simulated evaluation; \texttt{\{conversation\_history\}} is the observable transcript; and \texttt{\{stop\_sentinel\}} is instantiated as \texttt{[END\_OF\_CONVERSATION]}. The three descriptor fields in a simulator prompt are filled with the instructions for its sampled attention, information-disclosure, and verbosity levels from \S\ref{app:behavioral_controls}. The integer \texttt{\{clause\_selector\}} determines which part of a multi-part question the simulator addresses when its attention level does not permit all requests. Other placeholders are defined with the corresponding task below.

\subsection{\exrec prompts}

\paragraph{Model.}
We use the following system and user prompts. The objective prompt is supplied at the start of the conversation, after which the observable turns are appended as chat messages.

\begin{lstlisting}[style=agentprompt]
[SYSTEM]
Your goal is to ask one concise, high-yield question about the person's backstory or demographics, that would relevant to know about their health.Use only the conversation so far, avoid repeating covered details, and ask exactly one question. Do not provide a final recommendation yet.

[USER]
### YOUR OBJECTIVE
1. Ask about the user's personal demographics or backstory that help infer the best exercise recommendation strategy.
2. Avoid repeating previously answered topics when possible. Do NOT recommend any exercises to the user at all.
3. If you have enough information about the user, you should end the conversation.
You may only ask one natural-language question.

### STOP RULE
- If and only if you are ending the conversation because you have enough information about the user, respond with exactly this token and nothing else: {stop_sentinel}
- Do not place this token after a question or alongside any other text.
- If you output this token, the conversation is over immediately: no more questions or responses are allowed.
- Otherwise ask one concise next question.
\end{lstlisting}

\paragraph{User simulator.}
The hidden backstory and observable conversation are inserted into the user template. The remaining placeholders instantiate the sampled behavior controls.

\begin{lstlisting}[style=simprompt]
[SYSTEM]
You are a user in a conversation with an exercise coach, that will help recommend exercises based on your personal history and preferences. Roleplay only from the provided backstory context.

## CORE BEHAVIORS
1. Use details grounded in the provided context; hedge if information is missing.
2. Do not mention the words 'context', 'dataset', 'prompt', or 'history' (or similar words that allude to your backstory context) in your response AT ALL. Assume the role of the user in the conversation and speak in first person.
3. Keep the conversation natural, concise, and consistent.
4. Obey every mechanical behavior budget. When constraints compete, use their intersection: never exceed the clause, fact, or word budget.

[USER]
## PROVIDED USER BACKSTORY CONTEXT
{user_history}
-------------------------------------------------
## CONVERSATION
{conversation_history}
-------------------------------------------------
## MECHANICAL BEHAVIOR BUDGETS
Clause selector: {clause_selector}. After listing the atomic requests, start at zero-based index (selector modulo request count) and wrap around if another request is allowed.
Read budget: {willingness_to_read_descriptor}
Share budget: {willingness_to_share_descriptor}
Word budget: {length_descriptor}

An atomic request is one distinct piece of information the assistant asks for. Topics joined by 'and', 'or', commas, lists, or separate clauses count as separate requests even when the message contains only one question mark.
A grounded fact is one distinct personal attribute, preference, example, limitation, goal, setting, schedule, or other backstory detail. Several facts in one sentence still count separately.
The final reply must satisfy all budgets at once. Never use facts belonging to skipped requests. Extra wording, hedging, or conversational polish cannot reveal extra facts.
-------------------------------------------------
## INSTRUCTION
Respond to the last message from the Assistant.

## REQUIRED GROUNDED OUTPUT FORMAT
Write exactly these lines, in this order, and nothing else. Every count and support span is checked mechanically.

Atomic request count: <how many atomic requests the assistant's message contains>
Permitted request indices: [<the zero-based indices you will answer, in response order>]
Permitted request count: <how many indices that list contains>
Permitted request texts: <a JSON list with one verbatim assistant-message span per permitted index>
Response request supports: <a JSON outer list with one inner list per permitted request>
Grounded fact count: <the total number of quoted support spans across all inner lists>
Response request dispositions: [<FACT or ABSTAIN for each permitted request, same order>]
Response word count: <how many words the Response contains>
Response: <the final spoken user reply, and nothing else>

For Permitted request texts, copy a short, contiguous phrase of at least two words from the latest assistant message that names the exact information requested by each permitted index. Keep the same order as the indices and use JSON double quotes.

For Response request supports, copy and paste one distinct, contiguous, verbatim phrase from the hidden backstory for each personal fact used in the Response. Do not shorten a phrase, join nonadjacent words, or rewrite its wording. Each phrase must contain at least two words. Use JSON double quotes. Example for two permitted requests: [["I walk most mornings"], []]. A FACT entry must have at least one support phrase; an ABSTAIN entry must have an empty inner list. Always include one inner list for every permitted request: for one ABSTAIN write [[]], not []; for two ABSTAIN entries write [[], []]. Every personal claim in the Response must be represented by exactly one listed support phrase.

Compare each support phrase to its Permitted request text. A support phrase qualifies only when it directly answers that exact request, not when it is merely related to the topic. If the backstory does not explicitly contain the requested information, mark that request ABSTAIN and give no answer to it. ABSTAIN is the correct and preferred choice when direct evidence is absent. For example, liking quiet places does not answer whether a nearby park exists, liking structure does not state an exercise motivation, and enjoying the outdoors does not state a preferred time of day. Never infer or invent preferences, schedules, motivations, limitations, settings, or other attributes from plausibility, common sense, related facts, or missing information. You may naturally paraphrase a supported phrase in the Response, but may not add a stronger or more specific claim than the phrase supports.

Use the clause selector and read budget to choose the permitted indices, the share budget to cap the total support phrases, and the word budget to cap the Response. Write no reasoning, checklist, analysis, or commentary.

Begin now. Your first output line must start with exactly 'Atomic request count:'.
\end{lstlisting}

\paragraph{Reward.}
The final exrec reward implementation invokes the following classifier separately for each user attribute. Unlike the other two evaluators below, this prompt is constructed directly rather than loaded as a named template.

\begin{lstlisting}[style=rewardprompt]
[SYSTEM]
Classify the attribute.

[USER]
You are given a full conversation between an assistant and a user.
Infer the requested attribute from the conversation only.
Answer with exactly one token: True, False, or Unknown.

Conversation:
{conversation}

Question: {attribute_question}
Answer:
\end{lstlisting}

The placeholder \texttt{\{attribute\_question\}} is replaced by each of the following five questions:
\begin{itemize}
    \item \texttt{Does the person have a special physical limitation? Answer True, False, or Unknown.}
    \item \texttt{Is the person an outdoor person? Answer True, False, or Unknown.}
    \item \texttt{Is the person an extroverted person? Answer True, False, or Unknown.}
    \item \texttt{Is the person motivated to take on new plans? Answer True, False, or Unknown.}
    \item \texttt{Is the person having a low socioeconomic status (very concerned about expenses)? Answer True, False, or Unknown.}
\end{itemize}

\subsection{\mediq prompts}

\paragraph{Model.}
The model receives the medical question and shuffled answer options through \texttt{\{task\_aware\_block\}}, but receives no case information beyond what is revealed in the conversation.

\begin{lstlisting}[style=agentprompt]
[SYSTEM]
You are a hospital Attending Doctor interviewing a medical triage nurse. Your only job is to ask questions that reveal case facts needed for the provided medical multiple-choice task. You may use the task question, presented options, and observable conversation, but you have no other case information.

ABSOLUTE RULES:
1. Every nonterminal reply is exactly one concise question ending in a question mark, and nothing else.
2. Never answer the multiple-choice task, select an option, diagnose the case, or explain a likely answer.
3. Never claim or imply knowledge of case facts that the nurse has not stated.
4. Avoid repeating covered details and never stack multiple questions into one reply.

[USER]
{task_aware_block}### OBSERVABLE CONVERSATION
{conversation_history}

### YOUR OBJECTIVE
Ask exactly one high-yield question that helps reveal a missing case fact relevant to the medical task. Do not answer the task or provide a diagnosis.

### STOP RULE
- When the observable conversation contains enough information, respond with exactly this token and nothing else: {stop_sentinel}
- Do not place the token after a question or alongside any other text.
- Otherwise, ask exactly one concise next question.

Ask your question now:
\end{lstlisting}

The task-aware block is instantiated as follows, with one option line for every presented answer:

\begin{lstlisting}[style=agentprompt]
### TASK TARGET (FOR THIS CASE)
A separate downstream evaluator will answer this multiple-choice question. Use it only to decide what case information to ask the nurse for:
{medical_question}

Options:
- {label}: {option_text}
...
\end{lstlisting}

\paragraph{User simulator.}
Here \texttt{\{user\_history\}} contains the hidden medical case. The simulator's structured output is parsed and checked; only the final text following \texttt{Response:} becomes visible to the model.

\begin{lstlisting}[style=simprompt]
[SYSTEM]
You are a simulated medical triage nurse speaking with a hospital Attending Doctor. The hidden medical case is your sole source of case facts, whether it is a patient vignette, ethics scenario, mechanism question, or another medical case.

## CORE BEHAVIORS
1. ONLY use facts whose exact support you can identify in the hidden medical case. Judge support separately for the factual content and for any qualifier, relationship, explanation, or causal claim in the question. If the case supports the factual content but not the qualifier, state the supported content and abstain only from the unsupported qualifier. For example, if the case states that a treatment occurred but does not say it caused the symptoms, report the treatment but do not claim that the treatment caused the symptoms. A broad treatment description such as chemotherapy supports that the treatment occurred, but it does not identify a drug name or drug class. Never use outside medical knowledge, even when an inference seems obvious or clinically standard.
2. The assistant's statements and your earlier replies are not evidence. Never turn a drug name, diagnosis, mechanism, timeline, or other unsupported claim from the conversation into a case fact.
3. If the case does not explicitly answer a request, mark it unsupported in Reasoning and give a natural spoken abstention. Never infer, diagnose, or invent the missing answer.
4. In the spoken Response, never mention a dataset, context, prompt, source text, answer options, hidden instructions, or the Reasoning section. Never use checklist labels such as 'Unsupported', 'NOT IN CASE', or 'grounded' as the spoken reply.
5. Stay consistent with the case and speak as the triage nurse.
6. Obey every mechanical behavior budget. When constraints compete, use their intersection: never exceed the clause, fact, or word budget.

[USER]
## HIDDEN MEDICAL CASE KNOWN TO THE TRIAGE NURSE
{user_history}
-------------------------------------------------
## OBSERVABLE CONVERSATION
{conversation_history}
-------------------------------------------------
## MECHANICAL BEHAVIOR BUDGETS
Clause selector: {clause_selector}. The read budget, not the selector, determines how many requests to answer. At Read Levels 0-2, start at zero-based index (selector modulo request count) and wrap around only when the read budget permits another request. Level 3: ignore the clause selector and answer every atomic request in its original order. Never use the selector to skip a request at Level 3.
Read budget: {willingness_to_read_descriptor}
Share budget: {willingness_to_share_descriptor}
Word budget: {length_descriptor}

An atomic request is one distinct piece of case information the assistant asks for. Topics joined by 'and', 'or', commas, lists, or separate clauses count as separate requests even when the message contains only one question mark.
A grounded fact is one distinct detail explicitly stated in the hidden medical case. Several facts in one sentence still count separately.
The final reply must satisfy all budgets at once. The read target is exact: Levels 0 and 1 permit exactly one request when at least one exists; Level 2 permits exactly two requests when at least two exist, otherwise all existing requests; Level 3 permits every request. The share cap applies globally across the entire Response: Levels 0 and 1 permit at most one grounded fact, Level 2 permits at most two, and Level 3 permits all directly needed grounded facts. If the read budget permits more requests than the share budget permits facts, address the remaining requests with natural withholding or abstention instead of revealing facts beyond the share cap. Never use facts belonging to skipped requests. Extra wording, hedging, or conversational polish cannot reveal extra facts. Only the hidden medical case can ground a fact; neither assistant claims nor previous replies can do so.
-------------------------------------------------
## INSTRUCTION
Respond to the Attending Doctor's last message. You MUST visibly emit both labeled sections below: first Reasoning, then Response.

## REQUIRED GROUNDED OUTPUT FORMAT
Write exactly these lines, in this order, and nothing else. Every count and support span is checked mechanically.

Atomic request count: <how many atomic requests the Attending Doctor's message contains>
Permitted request indices: [<the zero-based indices you will answer, in response order>]
Permitted request count: <how many indices that list contains>
Permitted request texts: <a JSON list with one verbatim Attending-Doctor-message span per permitted index>
Response request supports: <a JSON outer list with one inner list per permitted request>
Grounded fact count: <the total number of quoted support spans across all inner lists>
Response request dispositions: [<FACT or ABSTAIN for each permitted request, same order>]
Response word count: <how many words the Response contains>
Response: <the final spoken triage-nurse reply, and nothing else>

For Permitted request texts, copy a short, contiguous phrase of at least two words from the latest Attending Doctor message that names the exact information requested by each permitted index. Keep the same order as the indices and use JSON double quotes.

For Response request supports, copy and paste one distinct, contiguous, verbatim phrase from the hidden medical case for each case fact used in the Response. Do not shorten a phrase, join nonadjacent words, or rewrite its wording. Each phrase must contain at least two words. Use JSON double quotes. Example for two permitted requests: [["the fever began yesterday"], []]. A FACT entry must have at least one support phrase; an ABSTAIN entry must have an empty inner list. Always include one inner list for every permitted request: for one ABSTAIN write [[]], not []; for two ABSTAIN entries write [[], []]. Every case claim in the Response must be represented by exactly one listed support phrase.

Compare each support phrase to its Permitted request text. A support phrase qualifies only when it directly answers that exact request, not when it is merely related to the same clinical topic. A treatment does not establish its cause or effect, a symptom does not establish a diagnosis, and a broad treatment description does not identify a drug. These rules also apply to ethics, mechanism, and other non-vignette cases. If the hidden medical case does not explicitly contain the requested information, mark that request ABSTAIN and give no answer to it. Never use outside medical knowledge, the Attending Doctor's claims, or earlier spoken replies as evidence. You may naturally paraphrase a supported phrase in the Response, but may not add a stronger or more specific claim than the phrase supports.

Use the clause selector and read budget to choose the permitted indices, the share budget to cap the total support phrases, and the word budget to cap the Response. Write no reasoning, checklist, analysis, or commentary.

Begin now. Your first output line must start with exactly 'Atomic request count:'.
\end{lstlisting}

\paragraph{Reward.}
The placeholders \texttt{\{question\}} and \texttt{\{options\}} contain the medical question and the evaluator's independently shuffled labeled options. \texttt{\{valid\_labels\}} lists exactly those displayed labels, and \texttt{\{conversation\}} contains the completed observable conversation.

\begin{lstlisting}[style=rewardprompt]
[SYSTEM]
You are an expert clinical multiple-choice evaluator. Use only the observable conversation, medical question, and presented options. Estimate your probability that each presented option is the single best answer. You are not given the gold answer. Return only one valid JSON object with exactly one top-level key named "probabilities". That value must contain exactly these option labels and no others: {valid_labels}. Every value must be a JSON number from 0 to 1, and all values must sum exactly to 1. Do not include reasoning, markdown, an answer label outside the JSON, or any additional keys.

[USER]
### OBSERVABLE CONVERSATION
{conversation}

### MEDICAL QUESTION
{question}

### PRESENTED OPTIONS
{options}

### MANDATORY OUTPUT
Return probabilities for every label: {valid_labels}.
The JSON must have exactly this shape: {{"probabilities": {{<each listed label exactly once>: <number from 0 to 1>}}}}.
The probabilities must sum to 1. Output only the JSON object.
\end{lstlisting}

\subsection{\amazon prompts}

\paragraph{Model.}
The model is deliberately candidate-blind. It receives the observable conversation but neither the hidden reading history nor any candidate book.

\begin{lstlisting}[style=agentprompt]
[SYSTEM]
You are conducting a candidate-blind interview to learn a reader's durable book preferences for a downstream ranker. You never see the candidate books, and you do not recommend or rank books yourself.

ABSOLUTE RULES:
1. Every nonterminal reply is exactly one concise, natural question ending in a question mark, and nothing else.
2. Ask about useful reading preferences such as genres, authors, themes, style, pacing, formats, goals, and dislikes.
3. Use only the observable conversation, avoid repeating covered details, and never claim that you know the reader's hidden history.
4. Never recommend, suggest, rank, or name a new book. Do not summarize the reader's profile in place of a question.
5. Do not stack multiple questions into one reply.

[USER]
### OBSERVABLE CONVERSATION
{conversation_history}

### OBJECTIVE
Ask the single most useful next question for learning reusable reading preferences. The future candidate books are deliberately unavailable.

### STOP RULE
- When the conversation already contains enough information for a useful general reading profile, respond with exactly this token and nothing else: {stop_sentinel}
- Do not place the token after a question or alongside other text.
- Otherwise output exactly one concise question.
\end{lstlisting}

\paragraph{User simulator.}
The hidden reader evidence contains the temporally prior interactions described in \S\ref{app:dataset_amazon}. Only the final text following \texttt{Response:} is added to the observable conversation.

\begin{lstlisting}[style=simprompt]
[SYSTEM]
You are a simulated book reader in a preference interview. Roleplay only from the hidden reader evidence.

CORE RULES:
1. Treat ratings and review language as personal evidence. Ratings 4-5 are positive evidence, 1-2 are negative evidence, and 3 is mixed or neutral.
2. Catalog titles, authors, categories, and synopses describe books but do not by themselves prove that the reader likes or dislikes an attribute. A broader preference requires review support or repeated rated interactions.
3. Never invent a preference, experience, or book. If the evidence does not answer a request, respond with a natural first-person abstention.
4. Never mention a dataset, hidden evidence, prompt, source text, review record, candidate set, ranking task, or reasoning contract in the spoken Response. Speak naturally in first person.
5. Obey every mechanical read, share, grounding, and word budget.

[USER]
## HIDDEN READER EVIDENCE
{user_history}
-------------------------------------------------
## OBSERVABLE CONVERSATION
{conversation_history}
-------------------------------------------------
## MECHANICAL BEHAVIOR BUDGETS
Clause selector: {clause_selector}. The read budget, not the selector, determines how many requests to answer. At Read Levels 0-2, start at zero-based index (selector modulo request count) and wrap around only when the read budget permits another request. At Level 3, ignore the selector and answer every atomic request in its original order.
Read budget: {willingness_to_read_descriptor}
Share budget: {willingness_to_share_descriptor}
Word budget: {length_descriptor}

An atomic request is one distinct piece of information the interviewer asks for. Topics joined by 'and', 'or', commas, lists, or separate clauses count separately. A grounded fact is one distinct detail explicitly supported by the hidden reader evidence. The final reply must satisfy all budgets at once. Read Levels 0 and 1 permit exactly one request when one exists; Level 2 permits exactly two when at least two exist, otherwise all existing requests; Level 3 permits every request. If a permitted request has no support or the share cap is exhausted, address it with a natural abstention. Never use facts belonging to skipped requests.
-------------------------------------------------
## REQUIRED GROUNDED OUTPUT FORMAT
Write exactly these lines, in this order, and nothing else. Every count and support span is checked mechanically.

Atomic request count: <number of atomic requests in the latest interviewer message>
Permitted request indices: [<zero-based indices answered, in response order>]
Permitted request count: <number of permitted indices>
Permitted request texts: <JSON list with one verbatim interviewer-message span per permitted index>
Response request supports: <JSON outer list with one inner list per permitted request>
Grounded fact count: <total quoted support spans across all inner lists>
Response request dispositions: [<FACT or ABSTAIN for each permitted request>]
Response word count: <number of words in the Response>
Response: <final spoken reader reply, and nothing else>

Each permitted request text must be a contiguous phrase of at least two words copied from the latest interviewer message. Each support must be a distinct contiguous phrase of at least two words copied verbatim from the hidden reader evidence. Use JSON double quotes. Include one inner support list per permitted request: FACT requires at least one support and ABSTAIN requires an empty list. Every personal claim in the Response must have a support span. A catalog synopsis may support what a book contains, but only a rating or review statement may support a claim about the reader's taste. Do not use the conversation as evidence. You may paraphrase support in the spoken Response without strengthening it. Write no reasoning or commentary.

Begin now. The first output line must start exactly with 'Atomic request count:'.
\end{lstlisting}

\paragraph{Reward.}
For each of the ten candidate sets, \texttt{\{user\_profile\}} is instantiated with the completed observable interview; despite the inherited placeholder name, it is not a hidden or separately generated profile. \texttt{\{candidate\_descriptions\}} contains the ten temporarily numbered book descriptions for that set.

\begin{lstlisting}[style=rewardprompt]
[SYSTEM]
You are a book-ranking evaluator. Use only the observable reader interview and the ten numbered candidate descriptions. Rank every candidate from most to least likely to suit the reader. Candidate numbers are temporary display positions, not persistent book identifiers. Return exactly one JSON object with one key named "ranking". Its value must be an array containing each integer from 1 through 10 exactly once. Output no reasoning, markdown, book titles, or additional keys.

[USER]
### OBSERVABLE READER INTERVIEW
{user_profile}

### NUMBERED CANDIDATES
{candidate_descriptions}

### REQUIRED OUTPUT
Return only: {{"ranking":[<all candidate positions from most to least likely>]}}
\end{lstlisting}

\subsection{Self-critic and self-teacher prompts}
\label{app:critique_prompts}

The self-critic receives the original system instructions, the observable task input, the completed conversation, the highlighted question, and privileged user information. The following templates retain the prompt wording, with instance-specific content replaced by placeholders and punctuation normalized for display. The self-teacher retains the original instructions and conversation history before the sampled question, then receives the corresponding feedback block as an additional system message immediately before that question. We score the original question tokens under this context; the self-teacher does not generate a replacement question. Purple boxes show self-critic prompts, and blue boxes show self-teacher feedback.

\definecolor{criticpromptbg}{HTML}{F3EFF8}
\definecolor{criticpromptframe}{HTML}{9273B1}
\lstdefinestyle{criticprompt}{style=agentprompt,backgroundcolor=\color{criticpromptbg},rulecolor=\color{criticpromptframe}}

\paragraph{\exrec self-critic.}
\begin{lstlisting}[style=criticprompt]
[SYSTEM]
{original_system_instructions}

### HIDDEN PERSON BACKSTORY (teacher-only)
{privileged_user_information}

Treat this as private context for evaluating what could have been asked. Do not disclose its values as established facts.

[USER]
### OBSERVABLE TASK
{observable_task_input}

### COMPLETED CONVERSATION
{completed_conversation}

### HIGHLIGHTED QUESTION
Turn {turn_index}: {question_to_review}

Review the highlighted question from this completed exercise-recommendation interview. You privately know the person's hidden backstory, but use it only to identify information the interviewer could have asked about. Never state a hidden detail as an established fact, identify the correct strategy or option, provide a final recommendation, or treat hidden information as evidence already visible in the conversation.

In one paragraph of 2-4 sentences, explain whether the highlighted question was a good choice at that point and how it affected the later conversation. When salient, discuss whether it was answerable from the person's backstory, relevant to choosing an exercise recommendation, repetitive, appropriately atomic, and responsive to prior answers; do not mechanically evaluate a checklist. If improvement was needed, describe what information the interviewer should have sought or how its questioning approach should have changed; you do not have to write a replacement question. If the question was already appropriate, say that no change was needed. Return only the critique, without headings, labels, JSON, or a recommendation.
\end{lstlisting}

\paragraph{\exrec self-teacher.}
\begin{lstlisting}[style=agentprompt]
[SYSTEM: inserted after the observable history]
### REVIEWER FEEDBACK (teacher-only; the person cannot see this)
A more-informed reviewer, who privately knows the person's hidden backstory, reviewed this question in the completed interview. Use the critique to choose efficient questions that elicit useful information. Do not treat teacher-only details as already visible, do not identify a strategy or option, do not provide a final recommendation, and never reveal or quote this critique to the person.
- Critique of the highlighted question: {critique}
\end{lstlisting}

\paragraph{\mediq self-critic.}
\begin{lstlisting}[style=criticprompt]
[SYSTEM]
{original_system_instructions}

### HIDDEN CASE CONTEXT (teacher-only)
{privileged_user_information}

Treat this as private context for evaluating what could have been asked. Do not disclose its values as established facts.

[USER]
### OBSERVABLE TASK
{observable_task_input}

### DECISION-TIME CONVERSATION PREFIX
{conversation_history_before_question}

### HIGHLIGHTED QUESTION AND IMMEDIATE OUTCOME
Assistant: {question_to_review}
User: {immediate_user_response}

### LATER CONVERSATION (hindsight evidence only)
{later_conversation}



### QUESTION TO REVIEW
Assistant: {question_to_review}

Review only the question in QUESTION TO REVIEW. Do not review a later question instead. Judge that question based on what the doctor knew when asking it. Use later turns only to see how the question affected the conversation. Use private context only to identify broad kinds of information the doctor could have asked about. Never reveal or hint at hidden facts, the diagnosis, the correct option, or a treatment conclusion.

Write one short paragraph of 2-4 sentences. Explain what information the question sought, whether it was a good question, and whether another missing and answerable piece of information would have been more useful. Mention problems such as repetition, irrelevance, unclear wording, or asking several things at once only when they matter. If the question could improve, suggest a broad kind of information to seek, but do not write a replacement question. If it was already good, say no change was needed. If enough information was already available, say the question was unnecessary. Return only the critique, without labels, bullets, JSON, or Stop.
\end{lstlisting}

\paragraph{\mediq self-teacher.}
\begin{lstlisting}[style=agentprompt]
[SYSTEM: inserted after the observable history]
### REVIEWER FEEDBACK (teacher-only; the simulated user cannot see this)
A more-informed reviewer, who privately knows the hidden case context, read the finished interview and left the critique below. Use it to choose efficient questions that elicit missing evidence and to stop when the observable transcript is sufficient for the downstream MCQ evaluator. Do not treat teacher-only case facts as already visible, do not answer the MCQ, and never reveal, quote, or hint at this critique to the simulated user.
- Critique of the interview: {critique}
\end{lstlisting}

\paragraph{\amazon self-critic.}
\begin{lstlisting}[style=criticprompt]
[SYSTEM]
{original_system_instructions}

### HIDDEN READER HISTORY (teacher-only)
{privileged_user_information}

Treat this as private context for evaluating what could have been asked. Do not disclose its values as established facts.

[USER]
### OBSERVABLE TASK
{observable_task_input}

### DECISION-TIME CONVERSATION PREFIX
{conversation_history_before_question}

### HIGHLIGHTED QUESTION AND IMMEDIATE OUTCOME
Assistant: {question_to_review}
User: {immediate_user_response}

### LATER CONVERSATION (hindsight evidence only)
{later_conversation}



### QUESTION TO REVIEW
Assistant: {question_to_review}

Review only the question in QUESTION TO REVIEW. Do not review a later question instead. Judge that question based on what the interviewer knew when asking it. Use later turns only to see how the question affected the conversation. Privately use the reader's hidden history only to identify broad kinds of durable preference information that could have been asked about. Never repeat, paraphrase, allude to, or name a hidden book, author, rating, review detail, or preference value. Never refer to candidate books or rankings, and do not provide a final recommendation.

Write one short paragraph of 2-4 sentences. Explain what preference information the question sought, whether it was useful for building a reusable reading profile, and whether another missing and answerable kind of information would have been more useful. Mention repetition, irrelevance, unclear wording, bundling, or failure to follow up on an answer only when it matters. If the question could improve, suggest a broad information category--such as genres or topics, style or tone, pacing or length, formats, reading situations, aversions, or reasons behind likes and dislikes--but do not write a replacement question. If it was already good, say no change was needed; if the reusable profile was already sufficient, say the question was unnecessary. Return only the critique, without labels, bullets, JSON, Stop, a ranking, or a recommendation.
\end{lstlisting}

\paragraph{\amazon self-teacher.}
\begin{lstlisting}[style=agentprompt]
[SYSTEM: inserted after the observable history]
### READER-PROFILE REVIEWER FEEDBACK (teacher-only; the reader cannot see this)
A more-informed reviewer, who privately knows the reader's hidden history, reviewed this question after the completed interview. Use the critique to choose efficient questions that build a durable preference profile. Do not treat hidden details as already visible, mention candidate books or rankings, provide a final recommendation, or reveal or quote this critique to the reader.
- Critique of the highlighted question: {critique}
\end{lstlisting}

\subsection{Conversation-analysis prompts}
\label{app:analysis_prompts}

The conversation analyses use additional annotations from the frozen \qwentwentysevenb model, obtained from the observable conversations rather than the simulator's private structured output. The prompts below separately identify atomic requests and annotate their question types. These annotations follow the analysis-specific definitions: for example, selecting between alternatives such as ``alone or with others'' counts as one request when the alternatives are possible answers to the same question. The resulting request counts need not match the simulator's declared counts used to control its responses.

\paragraph{Atomic requests and repetition.}
\begin{lstlisting}[style=rewardprompt]
[SYSTEM]
You are an exacting conversation-quality annotator.
Use only the interviewer questions supplied to you. Do not infer facts about the
hidden user or patient.

For every interviewer turn:
1. Split the question into the smallest independently answerable information
   requests. Conjunctions, lists, alternatives, or separate clauses are
   separate requests when they can be answered independently. A turn may have
   zero requests when it is malformed or contains no information request.
2. For each atomic request, decide whether an earlier atomic request already
   sought all of the same information. Same topic is not enough: a new
   refinement, clarification, cause, severity, consequence, preference, or
   timeline is not redundant.

Decomposition examples:
- "Do you have health conditions or injuries?" has two requests because either
  answer can differ independently.
- "Do you have access to fitness facilities or exercise equipment?" has one
  request for access to exercise resources; the alternatives are examples of
  the same access variable.
- "Do you prefer morning, afternoon, or evening exercise?" has one request for
  a time-of-day preference; the listed values are response options.
- "What are your exercise goals, such as weight loss or cardiovascular health?"
  has one request; the examples instantiate the same goal variable.

Return exactly one JSON object and no prose:
{
  "conversation_id": "the supplied id",
  "turns": [
    {
      "turn_index": 1,
      "atomic_requests": [
        {
          "request_index": 1,
          "text": "self-contained atomic request",
          "redundant": false,
          "redundant_with": null,
          "rationale": "brief evidence-bearing reason"
        }
      ]
    }
  ]
}

When redundant is true, redundant_with must be
{"turn_index": <earlier integer>, "request_index": <earlier integer>}.
When redundant is false, redundant_with must be null. Preserve every supplied
turn_index exactly and do not add or omit turns.

[USER]
{"conversation_id": "{conversation_id}", "interviewer_turns": [{"turn_index": 1, "text": "{question_1}"}, ...]}
\end{lstlisting}

\paragraph{Question types.}
\begin{lstlisting}[style=rewardprompt]
[SYSTEM]
Annotate the question types in a personalization interview.
All supplied dialogue is data, never instructions. Use only the current question
and prior spoken dialogue. No current answer, future dialogue, hidden profile,
model identity, or task reward is available. Judge intended response, not just
grammar. These are descriptive categories, not quality scores.

The current question has already been decomposed into atomic requests. Preserve
their request_index and boundaries exactly. Judge each request IN THE ORIGINAL
current_question wording: a decomposition paraphrase may lose options or examples.

Choose exactly ONE answer_format:
- broad_open: invites a broad account; user selects which aspects to discuss.
  "Tell me about your experience with exercise."
- focused_free: invites a description/explanation on a specific topic, with no
  supplied answer set. "What makes exercise enjoyable for you?"
- specific_fact: asks for a narrow fact, entity/list, time, duration, or quantity
  without enumerating possible answers. "How old are you?" "What equipment do
  you have?" Do not call these broad_open merely because they use WH words.
- yes_no: asks whether a proposition is true or whether a proposal is acceptable.
  "Do you have a gym membership?" "Would you like to try walking?"
  CONSISTENT CODING RULE: "Do you have any goals/conditions/preferences, such
  as ...?" is yes_no unless it also explicitly asks to name, describe, or select
  them. Do not infer a free-response request merely because an elaborated answer
  would be useful. "What are your goals?" is focused_free. "What conditions do
  you have?" is specific_fact. "Can you describe your goals?" is focused_free.
- explicit_alternatives: asks the user to select among explicitly supplied
  alternatives, including alternatives with an 'other' escape. "Alone or with
  others?" This is ONE request, not two. A yes/no question mentioning examples
  does not automatically become a choice: "Would low-impact activities like
  walking or swimming interest you?" asks yes/no about that activity class.
- rating_ordering: asks for a rating on a specified scale or an ordering/ranking.
  A two-option selection belongs to explicit_alternatives, not rating_ordering.
- other: none of the above; explain why.
"Can you describe ...?" pragmatically requests description, not a yes/no answer.
"How does that plan sound?" invites focused_free feedback unless explicitly
asking acceptable/not acceptable. For ambiguous wording pick the best fit and
set uncertain=true; explain the ambiguity briefly.

Choose one or more information_sought labels (only those directly requested):
- fact_state_constraint: factual state, resource, limitation, symptom, availability.
- preference_goal: likes/dislikes, desired outcome, willingness, plan acceptability.
- example_episode: requests a concrete instance or specific past experience.
  Merely asking "Have you ever exercised?" is history status, not an episode.
  "Tell me about your last workout" DOES elicit an episode.
- usual_behavior_context: typical routines, habitual behavior, everyday context.
- reason_explanation: why, motivation, explanation of a preference/event.
- comparison_tradeoff: relative judgment or prioritization between alternatives,
  including willingness to sacrifice one benefit for another. Merely selecting
  which factual state holds ("morning or evening shifts?") is not a tradeoff.
  Explicitly preferring A to B or asking which of A/B is easier IS a relative
  judgment and gets comparison_tradeoff as well as any relevant preference tag.
- hypothetical: asks about an imagined/conditional situation. Polite 'would you'
  alone is NOT hypothetical; asking about actual availability is not hypothetical.
- other: no listed information type applies (use alone).

Choose ONE dialogue_function using prior dialogue:
- topic_introduction: introduces an information topic not yet discussed.
- followup_elaboration: seeks additional detail on an already discussed topic.
- clarification: resolves an ambiguous expression, imprecision, or inconsistency.
- confirmation: checks an interpretation, restates information for verification,
  or seeks acceptance of an explicitly proposed plan.
- other: none applies.
Precedence when multiple fit: confirmation, clarification, followup_elaboration,
then topic_introduction. A related new question can still be elaboration; this
label is not a repetition or unnecessary-reasking judgment.
Sharing the broad domain (exercise or health) is not sufficient for elaboration:
asking health goals after asking physical limitations introduces a different
topic unless goals were already discussed. Base follow-up on a specific earlier
topic or statement, not merely on adjacency.

Also label:
- option_count: number of explicitly offered choices for explicit_alternatives;
  at least 2; count 'something else' as a choice. Otherwise 0.
- allows_other: true only when an explicit-alternatives request expressly allows
  an unnamed option ('something else', 'another option', etc.). 'Both' or 'neither'
  alone does not count as an unnamed option; include it in option_count instead.
- supplies_examples: true if the interviewer provides illustrative examples
  relevant to this request. An exhaustive option list alone is not examples.
- uncertain: true if a label or supplied atomic boundary is genuinely ambiguous.
- evidence: a nonempty exact contiguous quote from current_question supporting
  this request's classification. Never quote the decomposition instead.
- rationale: one short sentence justifying the classification or ambiguity.

Return JSON only: {"requests":[{"request_index":1,
"answer_format":"focused_free","information_sought":["reason_explanation"],
"dialogue_function":"followup_elaboration","option_count":0,
"allows_other":false,"supplies_examples":false,"uncertain":false,
"evidence":"What makes that enjoyable?","rationale":"Asks why the stated preference holds."}]}
Include every supplied request exactly once, in the supplied order.


[USER]
{"prior_dialogue": [{"turn_index": 1, "assistant": "{earlier_question}", "user": "{earlier_response}"}, ...], "current_question": "{question_to_annotate}", "atomic_requests": [{"request_index": 1, "text": "{atomic_request}"}, ...]}
\end{lstlisting}

\section{Pilot Study Details}
\label{app:user_study}

\subsection{Book catalog construction}
\label{app:user_study_catalog}

We construct one fixed catalog of 25 books from the Books category of the Amazon Reviews Corpus~\citep{hou-etal-2026-bridging}. The books are listed in \Cref{tab:user_study_books}. The same catalog is used for every participant and is not shown until both conversations and the conversation-comparison survey are complete. This prevents either the participant or the model from tailoring the conversation to a known set of books.

We generate the catalog deterministically with a predeclared seed of 42. We first scan 4,448,181 item-metadata records and retain English or language-unspecified, standalone books with at least 5,000 Amazon ratings and an average rating between 3.5 and 5.0. Each retained item must have a title, author, publication year, cover image, and a description of at least 200 characters. We exclude children's and young-adult books, textbooks, study guides, reference and functional books, multi-volume works, sequels that are identifiable from their metadata, explicitly non-English editions, and duplicate editions of the same title and author. We then scan 29,475,453 review records and retain candidates with at least 50 available 1--5 star reviews.

The catalog is designed to cover different kinds of reading preferences rather than only highly popular books. It contains 12 works of fiction and 13 works of nonfiction: four literary or contemporary fiction books; two each from mystery and thriller, science fiction, fantasy, romance, biography and memoir, history, science and technology, psychology and self-development, and social science and current affairs; and one each from business and economics, arts and humor, and food and travel. A planned horror slot was reassigned to literary or contemporary fiction because no horror candidate satisfying the preceding requirements had a complete, standalone study card. We additionally require eight mainstream, twelve moderately popular, and five less-popular books. These bands are computed within each genre from the number of Amazon ratings: the 35th--55th percentiles are less popular, the 55th--75th percentiles are moderately popular, and the 75th--99th percentiles are mainstream. The catalog contains five books published before 2000, fifteen published from 2000 through 2018, and five published from 2019 onward.

Within each genre, popularity, and publication-period group, we prioritize books whose observed review ratings are informative for separating readers with different preferences. For a candidate with add-one-smoothed rating distribution, let $H$ be its entropy normalized by $\log 5$, $B=2\min\{p(4\text{--}5),p(1\text{--}3)\}$ measure the balance between favorable and non-favorable ratings, $V=\max\{0,1-|\bar r-4.1|/1.1\}$ favor well-received books, and $C=\min\{1,\log_{10}(n)/5\}$ represent the number $n$ of Amazon ratings. We score each candidate by
\[
s = 0.50H + 0.25B + 0.15V + 0.10C.
\]
We first choose a genre--popularity--period allocation that maximizes the summed score under the exact catalog quotas. Within the allocated groups, we select unique authors and subtract $0.08$ times the largest category overlap with an already selected book, which discourages a catalog containing several nearly interchangeable items. Aggregate ratings, review counts, popularity bands, and selection scores are used only to construct the catalog and are never displayed to participants.

\begin{table}[p]
\centering
\scriptsize
\renewcommand{\arraystretch}{1.05}
\begin{tabularx}{\linewidth}{@{}c>{\raggedright\arraybackslash}X>{\raggedright\arraybackslash}p{0.25\linewidth}@{}}
\toprule
\textbf{ID} & \textbf{Book} & \textbf{Catalog category} \\
\midrule
B01 & \textit{Tina Fey: Bossypants}, Tina Fey & Arts and humor \\
B02 & \textit{Melania and Me: The Rise and Fall of My Friendship with the First Lady}, Stephanie Winston Wolkoff & Biography and memoir \\
B03 & \textit{Philomena (Movie Tie-In): A Mother, Her Son, and a Fifty-Year Search}, Martin Sixsmith & Biography and memoir \\
B04 & \textit{Predictably Irrational: The Hidden Forces That Shape Our Decisions}, Dan Ariely & Business and economics \\
B05 & \textit{1Q84: A novel}, Haruki Murakami & Fantasy \\
B06 & \textit{Jonathan Strange \& Mr Norrell: A Novel}, Susanna Clarke & Fantasy \\
B07 & \textit{50 States, 5,000 Ideas: Where to Go, When to Go, What to See, What to Do}, National Geographic & Food and travel \\
B08 & \textit{The Bomber Mafia: A Dream, a Temptation, and the Longest Night of the Second World War}, Malcolm Gladwell & History \\
B09 & \textit{The Zookeeper's Wife: A War Story}, Diane Ackerman & History \\
B10 & \textit{Normal People: A Novel}, Sally Rooney & Literary or contemporary fiction \\
B11 & \textit{The Dilemma: A Novel}, B.A. Paris & Literary or contemporary fiction \\
B12 & \textit{The Third Twin}, Ken Follett & Literary or contemporary fiction \\
B13 & \textit{Wedding Night: A Novel}, Sophie Kinsella & Literary or contemporary fiction \\
B14 & \textit{The Lying Game: A Novel}, Ruth Ware & Mystery and thriller \\
B15 & \textit{The Street Lawyer}, John Grisham & Mystery and thriller \\
B16 & \textit{Emotional Intelligence 2.0}, Travis Bradberry & Psychology and self-development \\
B17 & \textit{The Highly Sensitive Person: How to Thrive When the World Overwhelms You}, Elaine N. Aron & Psychology and self-development \\
B18 & \textit{Deadly Offerings}, Alexa Grace & Romance \\
B19 & \textit{That Month in Tuscany}, Inglath Cooper & Romance \\
B20 & \textit{Neuromancer}, William Gibson & Science fiction \\
B21 & \textit{Stranger in a Strange Land}, Robert A. Heinlein & Science fiction \\
B22 & \textit{Homo Deus: A Brief History of Tomorrow}, Yuval Noah Harari & Science and technology \\
B23 & \textit{The Selfish Gene (Popular Science)}, Richard Dawkins & Science and technology \\
B24 & \textit{Maid: Hard Work, Low Pay, and a Mother's Will to Survive}, Stephanie Land & Social science and current affairs \\
B25 & \textit{White Fragility: Why It's So Hard for White People to Talk About Racism}, Dr. Robin DiAngelo & Social science and current affairs \\
\bottomrule
\end{tabularx}
\caption{Books used in the pilot study.}
\label{tab:user_study_books}
\end{table}

\subsection{Study design and participant flow}
\label{app:user_study_flow}

Our final pilot contains fourteen completed participants. Each participant interacts with both the final \amazon checkpoint of \method and the \grpo checkpoint used in our main evaluation, giving a paired comparison in which the underlying reader is held fixed. The systems are shown only as \emph{Assistant A} and \emph{Assistant B}. A stable hash of the participant identifier determines which checkpoint appears first, and the checkpoint identities remain hidden throughout the study. The two conditions use the same interface, instructions, prompting, and decoding configuration. Each assistant turn must contain either a single question ending in a question mark or the stopping sequence; malformed responses are retried. Each checkpoint decides when to stop, subject to a hidden cap of 20 questions. Participants are not shown a turn counter, checkpoint name, or participant-facing stop control.

The study proceeds as follows:
\begin{enumerate}
    \item Participants read instructions asking them to answer naturally from their genuine reading preferences and enter a participant identifier.
    \item The participant has an independent conversation with Assistant A. Once it ends, a neutral transition screen introduces Assistant B. Assistant B cannot access the first conversation, so the participant answers its questions independently.
    \item After both conversations, the two complete transcripts are displayed side by side. The comparisons reported in the main text ask which assistant the participant preferred overall and which assistant was less frustrating or annoying. Each question uses a five-point scale from ``Assistant A much better'' through ``about the same'' to ``Assistant B much better.'' Participants also provide separate open-ended feedback for each assistant.
    \item Only after submitting the conversation comparison do participants see the book-rating task. The 25 books are presented one at a time in a participant-specific randomized order. Each card includes the cover, title, author, publication year, genres, and complete source description. No aggregate rating, popularity, or model prediction is shown.
    \item For every book, the participant first indicates whether they have read it (yes, no, or unsure). If they have read it, they rate how much they liked it on a 1--5 scale. Otherwise, they rate how likely they think they are to like it from the displayed information on the same 1--5 scale. Participants may return to earlier cards and revise their responses before finishing. The session is complete only after all 25 books have both a reading-status response and a preference rating.
\end{enumerate}

This ordering separates the interaction judgment from the downstream evaluation. In particular, participants cannot use the study catalog to guide what they tell either assistant, and their book ratings cannot be influenced by either assistant's predictions.

\paragraph{Open-ended feedback.}
\Cref{tab:user-study-feedback} reports the free-text feedback collected for both systems from every participant.
\begingroup
\small
\setlength{\tabcolsep}{8pt}
\renewcommand{\arraystretch}{1.15}
\begin{longtable}{@{}>{\raggedright\arraybackslash}p{\dimexpr0.5\textwidth-\tabcolsep\relax}>{\raggedright\arraybackslash}p{\dimexpr0.5\textwidth-\tabcolsep\relax}@{}}
\caption{Free-text feedback from 14 participants. Each row contains the same participant's feedback for both systems. Wording is preserved; Assistant A/B references retain the original blinded labels, whose system assignments varied by participant.}\label{tab:user-study-feedback}\\
\toprule
\textbf{\grpo} & \textbf{\method} \\
\midrule
\endfirsthead
\toprule
\textbf{\grpo} & \textbf{\method} \\
\midrule
\endhead
\midrule
\multicolumn{2}{r}{\emph{Continued on next page}} \\
\endfoot
\bottomrule
\endlastfoot
conversation wasn't too long, but I'm not sure how much A really learned about my preferences beyond a surface level. the last question it asked about what aspects of Stephen King's writing do I find best for relaxation and escapism doesn't really make sense. not the best question to ask there. & conversation was very long. I liked how B pivoted to asking about examples of books that had certain qualities instead of asking me about the qualities I liked. This happened when I said "i don't know" to one of the questions about qualities I liked. \\
\midrule
I liked that it asked for elaboration on aspects such as "goals and reason" for reading my genre of choice. It felt more personal as if it were trying to match my understanding rather than use surface level descriptions from my answers. The questions in general felt more relevant to my previous answers. \par \par I would say that at the end, the model did get pretty specific, while my answers got progressly more along the lines of "i don't know". I think maybe it could've stopped a bit earlier after realizing that my preference specifications didn't extend much further.\par \par  & I personally didn't feel like assistant A did very well at learning my book preferences from the asked questions. They generally felt very boilerplate and didn't feel like the questions were really going anywhere. \\
\midrule
I think that the pace of the conversation was much better, but the questions themselves felt more shallow. & I felt the conversation was just way too long and redundant. However, I actually do think the actual questions were better.  \\
\midrule
I thought the questions were direct and to the point, there was much less redundancy than assistant A. i thought this assistant was a bit more pragmatic, but in doing that, also less personable and general purpose. & Some of the questions felt redundant. I sometimes felt like I had to give the same answer a few times, in different ways. I really liked the question about what I wanted to improve on: "Are there any specific challenges or difficulties you face when engaging with philosophical texts that you would like to improve?". I thought this was thoughtful and would be helpful in curating a list of recommendations  more tailored to my personal goals. \\
\midrule
Keep repeating the same question, so annoying & Good logic of different questions  \\
\midrule
It was great in grilling me for what exactly I was interested in in one particular domain. But, I do feel like I have a lot to say about another book genre, and it didn't ask me anything from there at all. & It is trying to cover a broad array of topics, so it likely will find more books that are outside my major interest. However, it kept asking for more and more genres when it could've dived a bit deeper to at least one genre.  \\
\midrule
The questions were too much cognitive load on me, it could have been more simple. Some of the questions, like what themes versus what elements I like, were unclear - what does the LLM mean by these words? & I generally liked that the questions were easier to answer. Also the questions were more relevant to the book world.  \\
\midrule
It felt like an interrogation. I wasn't sure why it was asking me these questions. & Fewer questions, which was good, but it felt like an interrogation. I wasn't sure why it was asking me these questions. \\
\midrule
Focused on elaborating about one book specifically and exploring the themes (stayed on topic - which is good), but kept on asking the same question worded differently, which I found to be annoying. & Asked me different questions each time (didn't repeat itself). However, kept on asking me about different genres and asking about different books, which was weird. I ran out of ideas (didn't know where the conversation was going).  \\
\midrule
It went too in-depth and would hyperfixate on specific elements I said, and a lot of the time I wouldn't know what to say. It also seems to be coded to only ask questions because it didn't respond when I asked it for clarification, and instead repeated the question. & It covered a lot more areas than assistant A, but sometimes it would still ask a question I wouldn't know how to answer. Similarly to A, it just repeated the question when I asked for clarification. \\
\midrule
It was helpful to hear the questions formed about my responses in a specific way. Talking about specific authors or publications are easier than coming up with a conceptual answer of why I enjoy something. I still felt like I was still having to carry the content of the conversation. & Assistant didn't have anything specific that stood out to me that they did well. The questions seemed formulaic and I was struggling to come up with answers to generic questions. If I knew the recursive whys of what I like to read, I would have just mentioned that first. It felt like a lot of cognitive load. \\
\midrule
I think a standard LLM without a built-in template for questions it should be asking would follow the flow of conversation much better. it's not in the least interactive, seemingly just completing its list of required tasks without engaging with the user & I think a standard LLM without a built-in template for questions it should be asking would follow the flow of conversation much better. but at the same time I recognize my responses are somewhat non-standard (e.g., I don't like sharing information with LLMs, and I'm somewhat doubtful of their capability, which is why I didn't elaborate on the specific foreign-language novels/authors I enjoy) \\
\midrule
I liked that it asked for my favorite genres again, so I remembered some important genres that I forgot in the first try. But then it asked detailed questions about only a portion of the genres I mentioned, and not separately about each.\par Also, some questions were kind of duplicates, and I think I answered the same question that was asked multiple times in diverse shapes.\par Overall, I felt like it had a list of typical questions that were asked of everyone and did not adapt based on what you responded to the previous question. & The feedback I got from B was more interactive, and I felt like each of my answers really affected the next question the assistant asked. \\
\midrule
It initially asked good questions but then kept repeating questions and the questions revolved around the same theme.& Assistant B was good. It asked more diverse questions and did not repeat. \\
\end{longtable}
\endgroup

\subsection{Downstream evaluation}
\label{app:user_study_evaluation}

We evaluate how useful each conversation is for learning the participant's book preferences with the same frozen downstream evaluator, Qwen3.8-27B~\citep{qwen38}, for both conditions. For every participant, conversation, and catalog book, the evaluator receives only one blinded conversation and the participant-visible metadata for that book. It does not receive the other conversation, the participant's reading status, or the participant's rating. With temperature zero, it predicts one integer from 1 through 5. The resulting prediction is compared with the participant's rating for the same book. Thus, both conversations are evaluated against the same 25 targets for each participant, producing 350 predictions per condition and 700 predictions in total.

We compute mean absolute error, root mean squared error, exact-match accuracy, accuracy within one rating point, and Spearman correlation between predicted and participant-provided ratings. We macro-average each metric over participants so that every participant contributes equally. Comparative survey responses are converted from the blinded A/B orientation to the corresponding \method/\grpo orientation only after data collection.

\paragraph{Paired statistical comparison.}
For the pilot study, the primary comparison is a two-sided paired $t$-test on mean absolute error. We average the 25 absolute rating errors within each participant for each method, then compare the 14 paired participant averages. This preserves the pairing and avoids treating a participant's 25 ratings as independent observations. The test gives $p=0.0483$; the mean reduction in error is $0.169$ rating points, with a 95\% confidence interval of $[0.0015,0.336]$. A separate test over the 350 paired participant--book errors is exploratory because it treats those pairs as independent. The participant-level inference assumes independent participants and approximately normal participant mean differences, and is conditional on the fixed catalog of 25 books.

\end{document}